\documentclass[10pt,twocolumn,letterpaper]{article}

\usepackage[pagenumbers]{cvpr}

\usepackage[T1]{fontenc}
\usepackage{multirow}
\usepackage{tabularx}

\definecolor{cvprblue}{rgb}{0.21,0.49,0.74}
\usepackage[pagebackref,breaklinks,colorlinks,allcolors=cvprblue]{hyperref}
\usepackage{fontawesome5}
\usepackage{xcolor}

\usepackage{booktabs,multirow,array,graphicx,colortbl,hhline}

\newcommand{\Punctumcheck}{\ensuremath{\checkmark}}
\newcommand{\Punctumcross}{\ensuremath{\times}}

\definecolor{Punctumheader}{gray}{0.91}
\definecolor{Punctumgroup}{gray}{0.84}
\definecolor{Punctumstripe}{gray}{0.96}

\hypersetup{pdfauthor={Haojin He, Hao Tan, Zichang Tan, Ajian Liu, Sergio Escalera, Jun Wan},pdftitle={Punctum}}

\title{Punctum: Selective Token Extraction and Evidence Adaptation for AI-Generated Video Detection}

\author{
  Haojin He\textsuperscript{1,2}\quad
  Hao Tan\textsuperscript{2}\quad
  Zichang Tan\textsuperscript{3}\quad
  Ajian Liu\textsuperscript{2}\quad
  Sergio Escalera\textsuperscript{4}\quad
  Jun Wan\textsuperscript{2,1\textdagger}\\
  {\normalsize\textsuperscript{1}School of Artificial Intelligence, University of Chinese Academy of Sciences}\\
  {\normalsize\textsuperscript{2}State Key Laboratory of Multimodal Artificial Intelligence Systems,}\\
  {\normalsize Institute of Automation, Chinese Academy of Sciences}\\
  {\normalsize
    \textsuperscript{3}Sangfor Technologies Inc.\qquad
    \textsuperscript{4}University of Barcelona}\\[0.3em]
  {\small\ttfamily
    hehaojin2026@ia.ac.cn\quad
    tanhao2023@ia.ac.cn\quad
    jun.wan@ia.ac.cn}\\[0.45em]
  {\small
    \raisebox{-0.18em}{\includegraphics[height=1.12em]{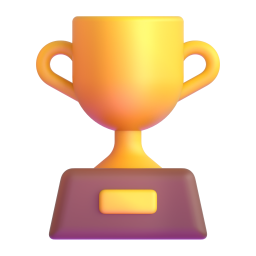}}\enspace
    \url{https://hehaojin.github.io/Punctum/}\qquad
    {\footnotesize\textcolor{violet!80!black}{\faGithub}}\enspace
    \url{https://github.com/hehaojin/Punctum}}
}

\begin{document}
\maketitle
\begingroup
  \renewcommand{\thefootnote}{\fnsymbol{footnote}}
  \footnotetext[2]{Corresponding author.}
\endgroup

\begin{abstract}
AI generated video detection aims to distinguish synthetic content from real videos. Dense readout aggregates features from pretrained visual encoders into video level representations. However, processing the full token grid mixes subtle temporal cues with redundant scene content, increasing downstream costs and diluting discriminative evidence. To address these challenges, we introduce Punctum, a framework that integrates with a range of pretrained image and video backbones to select the most informative subset of tokens and adapt contextual features for video detection. To identify these tokens while accounting for spatial displacement, we design a spatiotemporal token selection module that prioritizes locations with large residuals after local feature matching across adjacent time slices. To strengthen the temporal cues at these locations, we develop a context-guided evidence adaptation module that refines selected features and uses global video context to guide their fusion across encoder layers. From these fused features, we learn a video representation using labeled source videos and apply real reference scoring in the resulting feature space, treating local deviations from real training representations as evidence of generation. Experiments show that Punctum requires only 1.4\% of tokens for downstream readout to outperform readout using all tokens and uniform sampling with the same token budget, while consistently improving detection across multiple pretrained visual encoders.
\end{abstract}

\begin{figure}[t]
  \centering
  \includegraphics[width=\linewidth]{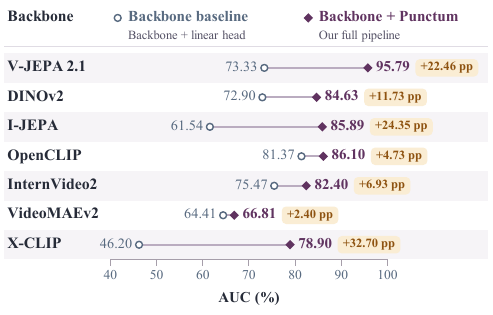}
  \caption{Comparison across seven frozen visual encoders on the AIGVDBench closed-source test set, measured by AUC (\%). Open circles show the performance of each frozen encoder followed by a linear classifier. Filled diamonds show the performance after adapting the same encoder's features for detection with Punctum. Punctum consistently improves detection across both image and video encoders, supporting its applicability across diverse pretrained visual backbones.}
  \label{fig:backbone-intro}
\end{figure}

\section{Introduction}
\label{sec:intro}
As video generation models improve the realism of individual frames, detecting synthetic videos increasingly depends on understanding how visual content evolves over time. Prior work characterizes these differences at multiple scales. DeCoF~\cite{ma2025detecting} models consistency across frames, while D3~\cite{zheng2025d3} and ReStraV~\cite{interno2026ai} examine second-order temporal statistics and the curvature of feature trajectories, respectively. At finer spatial scales, SPLIT~\cite{hyun2026split} and TSC-Net~\cite{shang2026temporal} investigate local texture flicker, structural instability, and temporal variations across frequency bands. Other studies identify excessive similarity across frames~\cite{brokman2026training} and overly stable token correspondences~\cite{wang2026mtor} as evidence of generation. Together, these findings show that discriminative temporal cues encompass both excessive and insufficient local variation. Effective detection therefore requires understanding where changes occur, what content they involve, and how they unfold over time.

Pretrained visual encoders provide a common foundation for this analysis through dense features that preserve contextual information at individual locations. However, reading the full token grid mixes subtle forensic cues with redundant scene content, increasing downstream storage and computation while diluting discriminative evidence during aggregation. Directly aggregating features without task-specific adaptation also makes it difficult to emphasize the local temporal differences that distinguish real from synthetic videos, limiting the discriminative power of the resulting video representation. These limitations motivate us to ask whether prioritizing the most informative temporal evidence from visual backbones and efficiently adapting its features can produce better representations for cross-generator detection than full token readout.

To address these challenges, we introduce Punctum, a framework for AI-generated video detection that combines informative token selection with lightweight representation adaptation. Punctum searches spatial neighborhoods in adjacent temporal slices for the best feature matches and ranks candidate locations by their matching residuals. It combines rankings across encoder depths and selects a shared set of locations within each spatiotemporal region to maintain coverage and correspondence across layers. Punctum then adapts the selected features at each depth, uses summaries of the full feature grid to guide their fusion, and aggregates the fused features into a video-level representation through learnable queries. We learn this representation using labeled real and synthetic videos from the source domain, and score test videos by their local deviation from a reference constructed from real source videos.

We evaluate Punctum on AIGVDBench~\cite{ma2026your} and GenVidBench~\cite{ni2026genvidbench} and apply the same detection framework to a range of recent frozen image and video encoders. As shown in~\Cref{fig:backbone-intro}, Punctum consistently outperforms the corresponding Last linear baseline across all seven evaluated encoders, where Last linear applies a linear classifier to final-layer features. These results demonstrate that selective readout and representation adaptation effectively exploit the contextual features of diverse visual backbones, providing a unified approach to AI-generated video detection.

Our main contributions are threefold.
\begin{itemize}
    \item We introduce Punctum, a simple yet effective framework for AI-generated video detection, which can be seamlessly integrated into diverse visual backbones with promising performance gains.

    \item We introduce spatiotemporal token selection and context-guided evidence adaptation to prioritize informative temporal evidence and strengthen its contribution to video-level discrimination, with global context guiding the fusion of adapted features.

    \item We achieve the highest average AUC on both AIGVDBench and GenVidBench, with only about 1.4\% of the default visual encoder's spatiotemporal tokens.
\end{itemize}

\section{Related work}
\label{sec:related}
\subsection{AI-generated video detection}
As generated videos become more visually convincing, detection has shifted from identifying synthesis artifacts in individual frames to examining how visual content evolves over time. Image-based detectors exploit pixel relationships, synthesis artifacts~\cite{zhou2026pgc,mu2026no} and pretrained visual features~\cite{wang2020cnn,tan2024rethinking,ojha2023towards,wang2026tranx,yan2026lorc,zou2026harnessing,wang2026fleet,li2026reduce}. Wavelet-band replacement~\cite{corvi2026seeing} and bit-plane noise amplification~\cite{cheng2026revealing} make subtle forensic traces more accessible to video detectors. Methods that compare frames characterize temporal differences between real and generated videos through frame-to-frame consistency, motion and geometry, second-order feature differences, and trajectory dynamics~\cite{ma2025detecting,zheng2025d3,interno2026ai,bai2024ai,chang2025far,he2026motionphys}. These differences can also take the form of unusually high similarity between frames~\cite{brokman2026training} or overly stable token correspondences~\cite{wang2026mtor}. To assess deviations from real videos, NSG-VD~\cite{zhang2026physics} and STALL~\cite{ben2026training} score test videos against statistics derived from real samples. TRACE~\cite{cao2026trace} extracts temporal features from a generative model's velocity responses and uses a feature center derived from real samples to guide representation learning. Multimodal approaches use pattern-aware reasoning, forensic tools and visual evidence to support explainable detection~\cite{tan2026veritas,tan2026agentic,liu2026evidence,li2026pate}, and reinforcement learning further improves perception and temporal reasoning in video forensics~\cite{tan2026videoveritas,park2026vidguard}.

Chameleon, WildFake and DF40 broaden evaluation coverage across perceptual difficulty, generation sources and manipulation types~\cite{yan2025sanity,hong2024wildfake,yan2024df40}, with related work further addressing temporal localization of manipulated activities~\cite{bao2026activityforensics}, spatial localization of generation defects~\cite{sheng2026agidefect} and weakly supervised localization of diffusion-edited regions~\cite{lee2026less}. At finer spatial scales, temporal cues can guide both video-level aggregation and the selection of inputs for further processing. DeMamba~\cite{chen2026demamba} and SPLIT~\cite{hyun2026split} model local changes in spatiotemporal regions and image patches, respectively, before aggregating the resulting evidence. V-PVP~\cite{cui2026rethinking} uses inter-frame feature differences to weight dense patch features and separately pools the magnitude of temporal changes in each channel. TSC-Net~\cite{shang2026temporal} selects pixel rows and columns from high- and low-frequency regions and assembles them into temporal slices before encoding. ForensicZip~\cite{lai2026forensiczip} combines cross-frame matching with frequency cues to select encoded visual tokens for a multimodal forensics model. Despite the growing use of local cues, many detectors still summarize them at the video level through dense weighted pooling or statistical aggregation. When discriminative evidence is concentrated at a few locations, such readouts make it difficult to retain the original features at those locations for further processing. The resulting representation can give little weight to subtle temporal deviations amid repeated scene content.

\begin{figure*}[t]
\centering
\includegraphics[width=\textwidth]{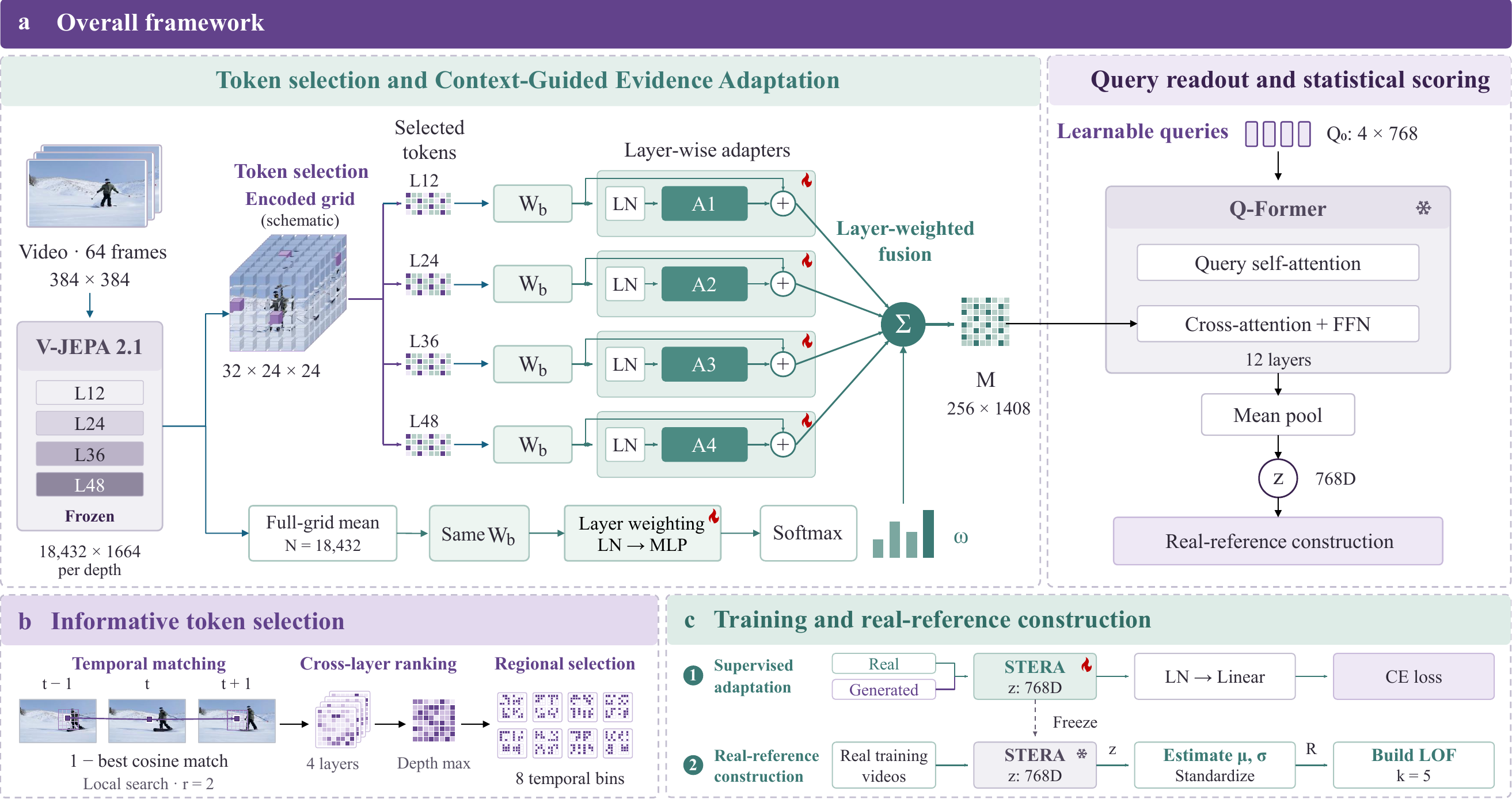}
\caption{Overview of Punctum for AI-generated video detection.
\textbf{(a) Overall framework.} A frozen visual encoder extracts features at multiple depths. Context-Guided Evidence Adaptation refines the features at shared locations and uses summaries of the full feature grids to weight their fusion across layers. A frozen Q-Former uses learnable queries to aggregate the fused evidence into a video representation for statistical scoring.
\textbf{(b) Informative token selection.} Punctum ranks locations by the residuals of their best local matches across adjacent time slices and combines these ranks across encoder layers. It retains the highest-ranked locations in each region to preserve spatiotemporal coverage.
\textbf{(c) Training and real-reference construction.} Punctum learns the video representation from labeled real and generated source videos. After training, we freeze the representation network and fit a Local Outlier Factor model to standardized embeddings of real source training videos.}
\label{fig:framework}
\end{figure*}

Advances in diffusion models and Transformers have broadened the focus of video generation from single-frame visual quality to coherent object motion and scene evolution. The Video Diffusion Models framework~\cite{ho2022video} extends diffusion denoising across multiple frames, and Make-A-Video~\cite{singer2022make} combines visual semantics learned from image-text pairs with motion learned from video. Several approaches build on pretrained image generators. CogVideo~\cite{hong2022cogvideo} uses training at multiple frame rates to improve text-video alignment. Text2Video-Zero~\cite{khachatryan2023text2video} and AnimateDiff~\cite{guo2023animatediff} extend image diffusion models with cross-frame attention and a plug-in motion module, respectively. Stable Video Diffusion (SVD)~\cite{blattmann2023stable} and VideoCrafter2~\cite{chen2024videocrafter2} improve data curation and training procedures, and I2VGen-XL~\cite{zhang2023i2vgen} refines image-conditioned videos through cascaded diffusion. MuseV~\cite{xia2024musev} uses visually conditioned parallel denoising to generate longer videos of virtual humans.

As training has scaled, Sora~\cite{brooks2024video}, Open-Sora~\cite{zheng2024open} and CogVideoX~\cite{yang2025cogvideox} have used diffusion Transformers on compressed spatiotemporal representations to model dependencies across longer sequences. The range of supported tasks has also grown. Mora~\cite{yuan2024mora} combines several generative modules to handle different tasks, and the Wan family~\cite{wan2025wan} extends a video foundation model to applications such as image-to-video generation and instruction-guided editing. Even when a generated video appears realistic and coherent overall, individual regions can still exhibit subtle temporal deviations, such as brief texture flicker, structural instability across frames or unusually smooth local changes.

\section{Method}
\label{sec:method}

An overview of Punctum is shown in~\Cref{fig:framework}. Punctum builds a compact detection representation by selecting spatiotemporal locations, adapting their features and aggregating them into a video-level representation. \Cref{sec:ste} describes local temporal matching and regional selection. \Cref{sec:ra} introduces feature adaptation, adaptive layer fusion and query readout. \Cref{sec:rsd} explains supervised adaptation and statistical scoring against real source videos.

\subsection{Spatiotemporal token selection}
\label{sec:ste}

Given a video $v$, a frozen encoder extracts features from $L$ depths on a shared spatiotemporal grid $\mathcal{P}$ with $N=THW$ locations. The dimensions $T$, $H$ and $W$ denote its temporal length, height and width, respectively. We denote the $D$-dimensional feature at location $p$ and depth $\ell$ by $\mathbf{x}_{\ell,p}$. We use V-JEPA~\cite{mur2026v} as the default encoder, uniformly sample 64 frames and extract the outputs of blocks 12, 24, 36 and 48.

\paragraph{Local temporal matching and scoring.}
\label{sec:novelty}

We prioritize locations whose features are less well explained by nearby temporal content. Because motion displaces corresponding content across spatial positions, we search a local neighborhood in adjacent temporal slices. For $p=(t,h,w)$, the neighborhood $\mathcal{N}(p)$ contains valid locations at $t-1$ and $t+1$ whose spatial coordinates differ from $(h,w)$ by at most two positions along either axis.

The dissimilarity to the best local temporal match gives the score
\begin{equation}
\nu_{\ell,p}
=1-\max_{p'\in\mathcal{N}(p)}
\hat{\mathbf{x}}_{\ell,p}^{\top}
\hat{\mathbf{x}}_{\ell,p'},
\label{eq:temporal_novelty}
\end{equation}
where $\hat{\mathbf{x}}_{\ell,p}$ is the normalized matching representation derived from the encoder feature $\mathbf{x}_{\ell,p}$, and $p'$ indexes candidate locations in $\mathcal{N}(p)$. The inner product measures similarity between normalized matching representations. A higher score $\nu_{\ell,p}$ indicates weaker correspondence even to the most similar candidate, giving that location higher priority for selection.

\paragraph{Cross-layer ranking and balanced regional selection.}
\label{sec:selection}

To compare responses across encoder depths, we convert score magnitudes into relative ranks. Within each video, we rank all locations independently at each layer and normalize the ranks as
\begin{equation}
r_{\ell,p}
=\frac{\operatorname{rank}(\nu_{\ell,p})-1}{N-1}.
\label{eq:rank_aggregation}
\end{equation}
Here, $r_{\ell,p}$ is the normalized rank at location $p$ in layer $\ell$, and $\operatorname{rank}$ assigns ascending ranks from one to $N$. We use $s_p=\max_{\ell}r_{\ell,p}$ as the selection score, giving priority to locations with a strong relative response at any extracted depth.

To preserve coverage across the video, we partition the grid into disjoint spatiotemporal regions and retain the same number of locations with the highest scores in each region. Their union forms the selected coordinate set $\mathcal{S}$. By default, an $8\times2\times2$ partition gives 32 regions, each containing $4\times12\times12$ grid positions. Retaining eight locations per region yields $m=256$ selected locations.

All layers use the same $\mathcal{S}$, preserving coordinate alignment for subsequent fusion. Selection follows dense encoding and retains approximately $1.39\%$ of the encoded locations for adaptation and readout.

\subsection{Context-Guided Evidence Adaptation}
\label{sec:ra}

The shared selection aligns evidence across encoder depths. We use this alignment to learn layer-specific feature updates and combine them according to the global video content, producing a fused memory for query readout.

\paragraph{Layer-wise feature adaptation.}
\label{sec:layer_adaptation}

A shared linear bridge $W_b\in\mathbb{R}^{d\times D}$ projects selected features from $D$ to $d$ dimensions, giving $\mathbf{b}_{\ell,p}=W_b\mathbf{x}_{\ell,p}$. Each layer then applies an independent bottleneck adapter with a residual connection,
\begin{equation}
\mathbf{e}_{\ell,p}
=\mathbf{b}_{\ell,p}
+\operatorname{MLP}_{\ell}
\bigl(\operatorname{LN}_{\ell}(\mathbf{b}_{\ell,p})\bigr).
\label{eq:layer_adapter}
\end{equation}
Here, $\mathbf{b}_{\ell,p}$ is the projected input, $\mathbf{e}_{\ell,p}$ is the adapted feature, and $\operatorname{LN}_{\ell}$ denotes layer normalization. The layer-specific $\operatorname{MLP}_{\ell}$ consists of an affine projection from $d$ dimensions to bottleneck width $b_a$, a GELU activation and an affine projection back to $d$ dimensions.

\paragraph{Adaptive layer weighting and fusion.}
\label{sec:fusion}

We condition the contribution of each depth on the full video. Averaging the original encoder features over the complete grid and applying the shared bridge gives
\begin{equation}
\mathbf{g}_{\ell}
=W_b\left(
\frac{1}{N}\sum_{p\in\mathcal{P}}\mathbf{x}_{\ell,p}
\right).
\end{equation}
Here, $\mathbf{g}_{\ell}\in\mathbb{R}^{d}$ is the global summary of layer $\ell$, computed from all $N$ encoded locations in $\mathcal{P}$. The bridge $W_b$ is the same projection used for the selected features.

A scoring network shared across layers maps each summary $\mathbf{g}_{\ell}$ to a scalar score $a_{\ell}$. The network consists of layer normalization, an affine hidden layer of width 64, GELU and a scalar output projection. A softmax across depths converts these scores into fusion weights,
\begin{equation}
w_{\ell}
=\frac{\exp(a_{\ell})}
{\sum_{j=1}^{L}\exp(a_j)}.
\label{eq:layer_weights}
\end{equation}
Here, $w_{\ell}$ is the weight assigned to layer $\ell$, $a_{\ell}$ is its score, and $j$ indexes the $L$ extracted depths. Each video has one set of weights determined by its global summaries, shared across all selected locations. We fuse the adapted features at each selected coordinate as
\begin{equation}
\mathbf{m}_p
=\sum_{\ell=1}^{L}w_{\ell}\mathbf{e}_{\ell,p},
\qquad p\in\mathcal{S}.
\label{eq:token_fusion}
\end{equation}
Here, $\mathbf{m}_p$ is the fused token at location $p$, and $\mathbf{e}_{\ell,p}$ is the adapted feature at that location in layer $\ell$.

\paragraph{Evidence readout.}
\label{sec:query}

We use a Q-Former~\cite{li2023blip} to aggregate the fused evidence. Its $q$ learnable query embeddings have dimension $d_q$, interact through self-attention and read $\mathbf{M}$ through cross-attention. Averaging the updated queries defines the video embedding,
\begin{equation}
\mathbf{z}(v)
=\frac{1}{q}\sum_{i=1}^{q}\mathbf{h}_i(v),
\end{equation}
where $\mathbf{h}_i(v)\in\mathbb{R}^{d_q}$ is the $i$-th updated query and $q$ is the number of queries. The resulting embedding $\mathbf{z}(v)\in\mathbb{R}^{d_q}$ consolidates the adapted evidence across selected locations into a compact representation for video-level discrimination.

\subsection{Training and real reference construction}
\label{sec:rsd}

To better detect across generators, Punctum uses this supervision to learn a discriminative representation and scores each test video by its local deviation from a statistical reference fitted to real training representations.

\paragraph{Supervised adaptation.}

We attach a binary classifier that applies layer normalization to $\mathbf{z}(v)$, followed by a linear layer with bias and a softmax. Given labeled source videos, we minimize the mean cross-entropy loss,
\begin{equation}
\mathcal{L}_{\mathrm{cls}}
=-\frac{1}{n_s}\sum_{i=1}^{n_s}
\log P(y_i\mid v_i),
\label{eq:supervised_loss}
\end{equation}
where $n_s$ is the number of source training videos, $v_i$ is the $i$-th video, $y_i$ is its label, and $P(y_i\mid v_i)$ is the classifier's predicted probability for that label. We use $y_i=0$ for real videos and $y_i=1$ for generated videos.

This supervision adapts the selected features and their aggregation for distinguishing real from generated videos.

\providecommand{\Punctumaigvdhead}[2][1]{%
  \raisebox{-0.5\height}{\scalebox{#1}[1]{\shortstack[c]{#2}}}%
}
\begin{table*}[t]
\caption{Per-setting AUC (\%) on 20 open source generator and task settings of AIGVDBench. Avg is the unweighted mean across settings. Bold and underlined scores indicate the best and second-best results, respectively.}
\label{tab:aigv-open}
\centering
\begingroup
\fontsize{7}{8.5}\selectfont
\setlength{\tabcolsep}{0pt}
\renewcommand{\arraystretch}{1.12}
\begin{tabular*}{\textwidth}{@{\extracolsep{\fill}}c*{20}{c}c@{}}
\toprule
\multirow{2}{*}{Method}
& \multicolumn{6}{c}{I2V}
& \multicolumn{12}{c}{T2V}
& \multicolumn{2}{c}{V2V}
& \multirow{2}{*}{Avg} \\
\cmidrule(lr){2-7}\cmidrule(lr){8-19}\cmidrule(lr){20-21}
& \Punctumaigvdhead[0.86]{Easy\\Animate}
& \Punctumaigvdhead{LTX}
& \Punctumaigvdhead[0.84]{Pyramid\\Flow}
& \Punctumaigvdhead[0.90]{SEINE}
& \Punctumaigvdhead{SVD}
& \Punctumaigvdhead[0.86]{Video\\Crafter}
& \Punctumaigvdhead[0.86]{Acc\\Video}
& \Punctumaigvdhead[0.84]{Animate\\Diff}
& \Punctumaigvdhead[0.74]{CogVideo\\X1.5}
& \Punctumaigvdhead[0.86]{Easy\\Animate}
& \Punctumaigvdhead[0.80]{Hunyuan}
& \Punctumaigvdhead{IPOC}
& \Punctumaigvdhead{LTX}
& \Punctumaigvdhead[0.86]{Open\\Sora}
& \Punctumaigvdhead[0.84]{Pyramid\\Flow}
& \Punctumaigvdhead[0.86]{Rep\\Video}
& \Punctumaigvdhead[0.86]{Video\\Crafter}
& \Punctumaigvdhead{Wan\\2.1}
& \Punctumaigvdhead[0.74]{CogVideo\\X1.5}
& \Punctumaigvdhead{LTX}
& \\
\midrule
\multicolumn{22}{c}{\textbf{AI-Generated Image Detection Models}} \\
\midrule
CNNSpot~\cite{wang2020cnn}
& 76.71 & 75.41 & 89.59 & 91.79 & 97.72 & 53.92 & 58.54 & 39.90 & 78.08 & 64.15 & 68.82 & 85.43 & 95.72 & \textbf{100.00} & 96.37 & 75.95 & 72.78 & 57.16 & 71.42 & 71.01 & 76.02 \\

UnivFD~\cite{ojha2023towards}
& 76.39 & 80.11 & 87.65 & 97.70 & 95.79 & 71.21 & 61.32 & 77.83 & 87.53 & 68.99 & 60.68 & 86.78 & 89.47 & \underline{99.99} & 94.24 & 79.78 & 87.59 & 54.28 & 81.94 & 73.14 & 80.62 \\

NPR~\cite{tan2024rethinking}
& 77.27 & 88.64 & 95.04 & 93.58 & 98.07 & 56.26 & 42.96 & 47.70 & 78.34 & 44.83 & 57.74 & 81.03 & 96.69 & \textbf{100.00} & 93.63 & 69.02 & 72.69 & 45.70 & 87.58 & 84.71 & 75.57 \\

DDA~\cite{chen2025dual}
& 55.44 & 52.00 & 64.36 & 62.55 & 72.19 & 40.60 & 64.03 & 67.84 & 67.15 & 73.67 & 66.97 & 58.09 & 61.06 & \textbf{100.00} & 83.45 & 52.04 & 62.72 & 62.63 & 52.92 & 50.81 & 63.53 \\

D3~\cite{zheng2025d3}
& 77.85 & 82.16 & 89.58 & 98.18 & 97.12 & 82.20 & 63.67 & 72.67 & 86.83 & 73.80 & 60.04 & 90.09 & 90.86 & \textbf{100.00} & 96.25 & 81.24 & 90.51 & 58.14 & 81.09 & 77.07 & 82.47 \\
\midrule
\multicolumn{22}{c}{\textbf{AI-Generated Video Detection Models}} \\
\midrule
DeMamba~\cite{chen2026demamba}
& 70.08 & 69.61 & 80.82 & 87.35 & 94.50 & 58.75 & 62.80 & 73.81 & 79.05 & 76.53 & 71.46 & 79.33 & 83.77 & \textbf{100.00} & 91.21 & 66.99 & 92.18 & 62.01 & 70.99 & 66.06 & 76.87 \\

DeCoF~\cite{ma2025detecting}
& 77.04 & 81.92 & 86.83 & 93.66 & 97.26 & 60.24 & 78.46 & 73.99 & 91.23 & 81.74 & 79.96 & 95.29 & 93.14 & \textbf{100.00} & 98.51 & 90.38 & 91.91 & 68.01 & 81.42 & 80.68 & 85.08 \\

WaveRep~\cite{corvi2026seeing}
& 49.74 & 48.66 & 49.40 & 49.60 & 49.03 & 49.44 & 48.89 & 49.03 & 50.04 & 51.69 & 46.37 & 49.85 & 50.66 & 50.27 & 51.28 & 49.31 & 52.63 & 49.42 & 46.86 & 49.00 & 49.56 \\

ReStraV~\cite{interno2026ai}
& 97.08 & 45.42 & 49.48 & 46.96 & 60.89 & 32.46 & 42.23 & 15.69 & 73.32 & 91.25 & 46.01 & 84.31 & 47.22 & 98.79 & 44.32 & 91.36 & 15.28 & 76.89 & 54.08 & 50.18 & 58.16 \\

Qwen2.5-ViT~\cite{li2026preserving}
& 51.14 & 48.75 & 53.85 & 51.78 & 50.69 & 50.05 & 56.67 & 50.46 & 60.53 & 52.27 & 56.84 & 58.04 & 52.30 & 60.70 & 55.85 & 54.85 & 55.25 & 51.88 & 57.07 & 50.20 & 53.96 \\

STALL~\cite{ben2026training}
& 50.29 & 46.47 & 47.41 & 45.12 & 50.05 & 54.02 & 56.89 & 67.25 & 55.52 & 62.23 & 59.58 & 62.68 & 46.17 & 60.21 & 56.15 & 54.88 & 64.06 & 57.93 & 49.95 & 48.52 & 54.77 \\

V-PVP~\cite{cui2026rethinking}
& 72.16 & 75.20 & 84.17 & 89.40 & 93.16 & 83.54 & 75.23 & 85.64 & 76.56 & 78.73 & 76.30 & 84.92 & 81.75 & 99.90 & 93.07 & 77.61 & 94.61 & 70.63 & 72.47 & 71.40 & 81.82 \\

TRACE~\cite{cao2026trace}
& \underline{98.41} & \textbf{99.06} & \underline{99.71} & \textbf{100.00} & \textbf{100.00} & \textbf{100.00} & \textbf{96.00} & \textbf{99.95} & \textbf{96.79} & \textbf{99.23} & \textbf{96.96} & \textbf{98.77} & \underline{99.57} & \textbf{100.00} & \underline{99.94} & \underline{95.91} & \textbf{100.00} & \underline{84.11} & \underline{97.51} & \underline{97.12} & \underline{97.95} \\
\midrule
\textbf{Punctum (Ours)}
& \textbf{98.53}
& \underline{98.54}
& \textbf{99.93}
& \underline{99.99}
& \underline{99.98}
& \underline{99.97}
& \underline{95.00}
& \underline{99.94}
& \underline{96.68}
& \underline{98.45}
& \underline{95.10}
& \underline{98.08}
& \textbf{99.92}
& \textbf{100.00}
& \textbf{99.95}
& \textbf{97.31}
& \underline{99.96}
& \textbf{94.01}
& \textbf{97.58}
& \textbf{97.48}
& \textbf{98.32} \\
\bottomrule
\end{tabular*}
\endgroup
\end{table*}

\paragraph{Real reference construction.}

After supervised adaptation, we freeze the representation network and extract embeddings from real source training videos. Reference construction uses the query mean $\mathbf{z}(v)$ before the classifier's layer normalization. We standardize each embedding dimension using statistics estimated from these real videos,
\begin{equation}
\widetilde{z}_j(v)
=\frac{z_j(v)-\mu_j}{\sigma_j}.
\end{equation}
Here, $z_j(v)$ and $\widetilde{z}_j(v)$ are the $j$-th entries of the original embedding $\mathbf{z}(v)$ and standardized embedding $\widetilde{\mathbf{z}}(v)$, respectively. The quantities $\mu_j$ and $\sigma_j$ are the corresponding mean and sample standard deviation estimated from real training videos.

We fit a Local Outlier Factor model to this reference in novelty detection mode, using $k=5$ Euclidean nearest neighbors. The reachability distance between an embedding and a real reference neighbor is
\begin{equation}
d_{\mathrm{reach}}(\mathbf{u},\mathbf{o})
=\max\left\{
d_k(\mathbf{o}),
\lVert\mathbf{u}-\mathbf{o}\rVert_2
\right\}.
\label{eq:local_density}
\end{equation}
Here, $\mathbf{u}$ is a standardized embedding, $\mathbf{o}$ is one of its real reference neighbors, and $d_k(\mathbf{o})$ is the distance from $\mathbf{o}$ to its $k$-th nearest reference neighbor. The norm $\lVert\mathbf{u}-\mathbf{o}\rVert_2$ denotes their Euclidean distance.

The reciprocal of the mean reachability distance defines the local reachability density,
\begin{equation}
\operatorname{lrd}_k(\mathbf{u})
=\left[
\frac{1}{k}
\sum_{\mathbf{o}\in\mathcal{N}_k(\mathbf{u})}
d_{\mathrm{reach}}(\mathbf{u},\mathbf{o})
\right]^{-1}.
\end{equation}
Here, $\mathcal{N}_k(\mathbf{u})$ contains the $k$ nearest real reference embeddings to $\mathbf{u}$, and $\operatorname{lrd}_k(\mathbf{u})$ denotes the local reachability density of $\mathbf{u}$. Reference embeddings are excluded from their own neighborhoods when computing these densities.

For a test video, we average the neighbor-to-query density ratios to obtain the anomaly score,
\begin{equation}
s(v)
=\frac{1}{k}
\sum_{\mathbf{o}\in\mathcal{N}_k(\widetilde{\mathbf{z}}(v))}
\frac{\operatorname{lrd}_k(\mathbf{o})}
{\operatorname{lrd}_k(\widetilde{\mathbf{z}}(v))}.
\label{eq:lof_score}
\end{equation}
Here, $\widetilde{\mathbf{z}}(v)$ is the standardized test embedding, and $\operatorname{lrd}_k(\mathbf{o})$ and $\operatorname{lrd}_k(\widetilde{\mathbf{z}}(v))$ are the local reachability densities of its real reference neighbor and the test embedding, respectively. Higher scores indicate lower density relative to real neighbors and thus greater departure from the real reference. In implementation, $s(v)$ is the negative of \texttt{score\_samples} returned in novelty mode.

For binary detection, we calibrate the fixed scorer using a separate set of real source validation videos. Each test score receives an upper-tail rank relative to their calibration scores,
\begin{equation}
p_{\mathrm{real}}(v)
=\frac{1+\sum_{i=1}^{n_C}\mathbf{1}\{c_i\geq s(v)\}}
{n_C+1}.
\label{eq:real_calibration}
\end{equation}
Here, $c_i$ is the anomaly score of the $i$-th real calibration video, $n_C$ is the number of calibration videos, and $\mathbf{1}\{\cdot\}$ equals one when its condition holds and zero otherwise. We predict generated when $p_{\mathrm{real}}(v)\leq0.05$ and real otherwise. The continuous anomaly score $s(v)$ is used for ranking, while calibration determines the binary operating point.

\section{Experiments}
\label{sec:experiments}

We evaluate cross-generator detection performance, examine the contributions of the three components, and analyze how token selection and statistical scoring affect the resulting detector.

\subsection{Experimental setup}
\label{sec:setup}
\paragraph{Datasets and protocols.}
We evaluate Punctum on AIGVDBench~\cite{ma2026your} and GenVidBench~\cite{ni2026genvidbench}. For AIGVDBench, we use real videos and Open-Sora-generated videos for source training and evaluate the complete open-source and closed-source tests separately. The open-source table covers 20 settings across image-to-video, text-to-video, and video-to-video generation; the closed-source table covers the 11 test subsets listed in \Cref{tab:aigv-closed}. For GenVidBench, we consider the cross-source and cross-generator protocol with Pair1 for training and Pair2 for testing.

\paragraph{Evaluation metrics.}
We report area under the ROC curve (AUC), with generated videos as the positive class. Main comparison tables report AUC for each generator or generation setting, evaluated against the corresponding real-video pool. AVG denotes the unweighted arithmetic mean of the displayed per-generator AUCs. All tabulated metrics are expressed as percentages.

\providecommand{\Punctumaigvdhead}[2][1]{%
  \raisebox{-0.5\height}{\scalebox{#1}[1]{\shortstack[c]{#2}}}%
}
\begin{table*}[t]
\caption{Per-setting AUC (\%) on the 11 closed source test subsets of AIGVDBench. Avg is the unweighted mean across settings. Bold and underline mark the best and second-best scores before rounding, respectively.}
\label{tab:aigv-closed}
\centering
\begingroup
\small
\setlength{\tabcolsep}{0pt}
\renewcommand{\arraystretch}{1.12}
\begin{tabular*}{\textwidth}{@{\extracolsep{\fill}}c*{11}{c}c@{}}
\toprule
\multirow{2}{*}{Method}
& \multicolumn{11}{c}{Closed-source test subsets}
& \multirow{2}{*}{Avg} \\
\cmidrule(lr){2-12}
& \Punctumaigvdhead{Gen2}
& \Punctumaigvdhead{Gen3}
& \Punctumaigvdhead{Jimeng}
& \Punctumaigvdhead{Luma}
& \Punctumaigvdhead{Open\\Sora}
& \Punctumaigvdhead{Sora}
& \Punctumaigvdhead{CausVid\\24 fps}
& \Punctumaigvdhead{Kling}
& \Punctumaigvdhead{Pika}
& \Punctumaigvdhead{Vidu}
& \Punctumaigvdhead{Wan}
& \\
\midrule
\multicolumn{13}{c}{\textbf{AI-Generated Image Detection Models}} \\
\midrule
CNNSpot~\cite{wang2020cnn}
& 37.23 & 60.95 & 15.72 & 57.38 & 61.64 & 59.71 & 69.60 & 52.88 & 63.08 & 75.54 & 54.47 & 55.29 \\

UnivFD~\cite{ojha2023towards}
& 41.04 & 46.20 & 23.89 & 51.35 & 75.17 & 52.65 & 82.24 & 61.47 & 54.27 & 72.59 & 54.52 & 55.94 \\

NPR~\cite{tan2024rethinking}
& 24.70 & 47.85 & 3.19 & 50.51 & 61.95 & 50.37 & 38.31 & 50.70 & 63.16 & 70.34 & 43.99 & 45.92 \\

DDA~\cite{chen2025dual}
& 65.97 & 72.90 & 64.86 & 69.54 & 83.44 & 72.88 & 69.89 & 71.22 & 65.97 & 73.80 & 69.41 & 70.90 \\

D3~\cite{zheng2025d3}
& 36.59 & 41.77 & 31.97 & 42.34 & 67.67 & 42.72 & 82.57 & 60.92 & 51.82 & 66.09 & 50.27 & 52.25 \\
\midrule
\multicolumn{13}{c}{\textbf{AI-Generated Video Detection Models}} \\
\midrule
DeMamba~\cite{chen2026demamba}
& 68.57 & 64.46 & 54.10 & 61.67 & 78.56 & 66.44 & 68.63 & 54.98 & 76.26 & 72.54 & 57.22 & 65.77 \\

DeCoF~\cite{ma2025detecting}
& 54.31 & 69.45 & 29.02 & 73.18 & 90.69 & 74.85 & 95.48 & 74.54 & 83.10 & 84.41 & 70.82 & 72.71 \\

WaveRep~\cite{corvi2026seeing}
& 56.27 & 53.20 & 52.56 & 51.44 & 55.20 & 57.26 & 54.78 & 48.16 & 53.04 & 55.04 & 52.12 & 53.55 \\

ReStraV~\cite{interno2026ai}
& 20.84 & 41.24 & 16.78 & 37.34 & 41.55 & 57.55 & 42.21 & 43.14 & 39.20 & 45.32 & 54.90 & 40.01 \\

Qwen2.5-ViT~\cite{li2026preserving}
& 71.92 & 57.40 & 71.19 & 55.52 & 63.76 & 53.06 & 57.36 & 50.42 & 58.53 & 54.64 & 53.06 & 58.80 \\

STALL~\cite{ben2026training}
& 85.48 & 79.22 & 77.89 & 81.43 & 82.27 & 74.98 & 80.56 & 72.10 & 79.80 & 70.74 & 74.68 & 78.10 \\

V-PVP~\cite{cui2026rethinking}
& 74.35 & 76.28 & 63.22 & 69.80 & 87.74 & 70.55 & 71.99 & 72.92 & 90.23 & 77.55 & 70.66 & 75.03 \\

TRACE~\cite{cao2026trace}
& \textbf{99.48} & \underline{93.11} & \textbf{99.50} & \textbf{97.20} & \textbf{99.38} & \underline{81.52} & \underline{97.94} & \textbf{97.47} & \textbf{99.86} & \underline{92.98} & \underline{87.80} & \underline{95.11} \\
\midrule
\textbf{Punctum (Ours)}
& \underline{98.53} & \textbf{94.86} & \underline{96.71} & \underline{94.75} & \underline{94.56} & \textbf{92.18} & \textbf{99.11} & \underline{95.49} & \underline{98.74} & \textbf{95.86} & \textbf{92.87} & \textbf{95.79} \\
\bottomrule
\end{tabular*}
\endgroup
\end{table*}

\begin{table}[t]
\caption{Per-generator AUC (\%) on GenVidBench. AVG is the arithmetic mean over MuseV, SVD, CogVideo, and Mora. Best in each column is bold and second best is underlined.}
\label{tab:genvidbench}
\centering
\begingroup
\small
\setlength{\tabcolsep}{0pt}
\begin{tabular*}{\columnwidth}{@{\extracolsep{\fill}}lccccc@{}}
\hline
Method & MuseV & SVD & CogVideo & Mora & AVG \\
\hline
\multicolumn{6}{c}{\textit{AI-Generated Image Detection Models}} \\
\hline
NPR~\cite{tan2024rethinking} & 48.87 & 30.03 & 91.27 & 30.89 & 50.26 \\
MIRROR~\cite{liu2026mirror} & 77.29 & 74.59 & 59.93 & 91.42 & 75.81 \\
UnivFD~\cite{ojha2023towards} & 65.79 & 55.37 & 97.40 & 96.46 & 78.76 \\
Effort~\cite{yan2024orthogonal} & 65.85 & 55.51 & 97.88 & 97.08 & 79.08 \\
DDA~\cite{chen2025dual} & 91.72 & 87.40 & 96.92 & 95.12 & 92.79 \\
\hline
\multicolumn{6}{c}{\textit{AI-Generated Video Detection Models}} \\
\hline
NSG-VD~\cite{zhang2026physics} & 78.26 & 63.99 & 72.83 & 61.80 & 69.22 \\
DeCoF~\cite{ma2025detecting} & 57.51 & 52.44 & 93.55 & 89.72 & 73.30 \\
DeMamba~\cite{chen2026demamba} & 88.46 & 73.05 & \underline{98.80} & \textbf{99.80} & 90.03 \\
ReStraV~\cite{interno2026ai} & 86.04 & 82.12 & 96.97 & 95.99 & 90.28 \\
V-PVP~\cite{cui2026rethinking} & 90.27 & \underline{88.63} & 97.79 & 98.30 & \underline{93.75} \\
\hline
\multicolumn{6}{c}{\textit{Video Classification Models}} \\
\hline
UniFormerV2~\cite{li2023uniformerv2} & 66.66 & 64.42 & 59.63 & 88.78 & 69.87 \\
VideoMAE~\cite{tong2022videomae} & 82.14 & 81.78 & 94.55 & 95.89 & 88.59 \\
TimeSformer~\cite{bertasius2021space} & 89.06 & 85.92 & 91.72 & 98.00 & 91.18 \\
I3D~\cite{carreira2017quo} & \underline{91.91} & 87.17 & 94.85 & 97.12 & 92.76 \\
SlowFast~\cite{feichtenhofer2019slowfast} & 89.85 & 85.24 & 98.64 & 98.06 & 92.95 \\
\hline
\textbf{Punctum (Ours)} & \textbf{97.95} & \textbf{97.08} & \textbf{99.93} & \underline{99.29} & \textbf{98.56} \\
\hline
\end{tabular*}
\endgroup
\end{table}

\subsection{Main results}
\label{sec:main-results}
We follow the original data splits of AIGVDBench~\cite{ma2026your} and GenVidBench~\cite{ni2026genvidbench}. On AIGVDBench, we train Punctum on real and Open-Sora-generated videos and evaluate on test videos from multiple open and closed source generators.

On GenVidBench, training uses Vript real videos and Pair1 videos generated by Pika, VideoCrafter2, ModelScope, and Text2Video-Zero. Testing uses HD-VG-130M real videos and Pair2 videos generated by MuseV, SVD, CogVideo, and Mora.

\subsection{Ablation studies}
\label{sec:ablations}

\Cref{tab:modules} evaluates spatiotemporal token selection (STS), context-guided evidence adaptation (CEA), and real reference scoring (RRS). On the full test set, adding CEA to STS improves AUC from 85.09\% to 90.64\% with the same 256 selected tokens, highlighting the importance of task-specific adaptation and aggregation. RRS further increases AUC to 95.79\% using the same learned representations. This gain shows that evaluating these representations against real video neighborhoods provides a more effective detection criterion than the classifier output, complementing the discriminative features learned through source supervision.

\begin{table}[t]
\caption{Ablation of module combinations on AIGVDBench. AUC (\%) is reported for the baseline, individual modules, pairwise combinations, and the complete pipeline, with generated videos as the positive class. $\Delta$ denotes the AUC gain over the baseline in percentage points.}
\label{tab:modules}
\centering
\small
\begin{tabular*}{\columnwidth}{@{\extracolsep{\fill}}cccccc@{}}
\toprule
No. & STS & CEA & RRS & AUC & $\Delta$ \\
\midrule
1 & \Punctumcross & \Punctumcross & \Punctumcross & 71.35 & / \\
2 & \Punctumcheck & \Punctumcross & \Punctumcross & 85.09 & +13.74 \\
3 & \Punctumcross & \Punctumcheck & \Punctumcross & 80.83 & +9.48 \\
4 & \Punctumcross & \Punctumcross & \Punctumcheck & 86.69 & +15.34 \\
5 & \Punctumcross & \Punctumcheck & \Punctumcheck & 92.08 & +20.73 \\
6 & \Punctumcheck & \Punctumcross & \Punctumcheck & 85.05 & +13.70 \\
7 & \Punctumcheck & \Punctumcheck & \Punctumcross & 90.64 & +19.29 \\
8 & \Punctumcheck & \Punctumcheck & \Punctumcheck & \textbf{95.79} & \textbf{+24.44} \\
\bottomrule
\end{tabular*}
\end{table}

\subsection{Analysis}
\label{sec:analysis}

\begin{figure}[t]
\centering
\IfFileExists{figures/token_budget.pdf}{%
  \includegraphics[width=\linewidth]{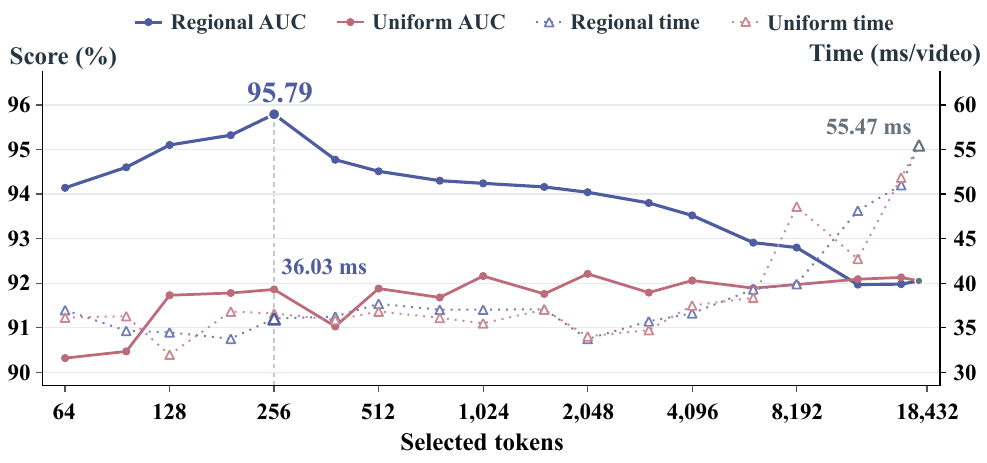}%
}{%
  \fbox{\parbox[c][0.47\linewidth][c]{0.94\linewidth}{\centering
  Token selection and budget\\[5pt]
  Regional versus Uniform\\
  AUC and downstream forward latency\\
  Log$_2$ axis from 64 to 18,432}}
}
\caption{Token budget, detection performance, and efficiency analysis on AIGVDBench. Purple and rose denote Regional and Uniform selection, respectively. Solid lines with circles report AUC against the left axis, and dotted lines with triangles report latency against the right axis. The horizontal axis uses a base-2 logarithmic scale.}
\label{fig:token-budget}
\end{figure}

\paragraph{Token selection and budget.}
We compare Regional selection with Uniform sampling on AIGVDBench at budgets ranging from 64 to 18,432 tokens. Regional selection retains the highest-ranked locations according to temporal matching, whereas Uniform sampling retains evenly spaced locations. As shown in~\Cref{fig:token-budget}, Regional selection reaches its highest AUC at 256 tokens, outperforming Uniform sampling by 3.93 percentage points at the same budget. Its AUC declines as more locations are retained. These results show that increasing the token budget alone does not necessarily improve detection, highlighting the importance of prioritizing informative tokens and applying targeted adaptation to their features.

\paragraph{Efficiency analysis.}
As shown in~\Cref{fig:token-budget}, Regional selection achieves the highest AUC with 256 tokens, retaining only 1.4\% of the encoded locations. At this budget, it reduces downstream forward latency by about 35\% relative to full-grid readout, from 55.47 to 36.03 ms per video. Uniform sampling takes 36.60 ms per video at the same budget, so Regional selection delivers higher AUC at comparable latency.

\begin{figure}[!b]
\centering
\includegraphics[width=\linewidth]{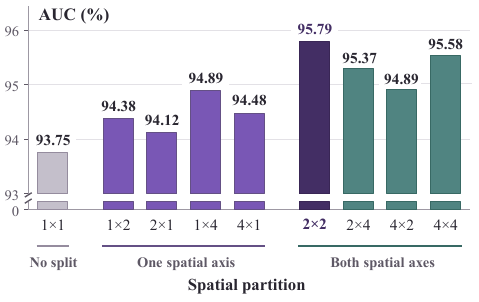}
\caption{AUC across spatial partitions with eight temporal bins and a fixed budget of 256 tokens. The bars are grouped by whether the spatial grid is split along zero, one, or both axes.}
\label{fig:spatial-partition}
\end{figure}

\begin{figure}[t]
\centering
\includegraphics[width=\linewidth]{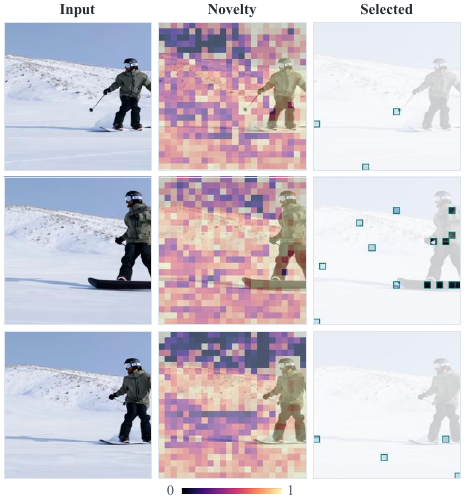}
\caption{Visualization of spatiotemporal token selection. Rows show sampled timestamps from the same video, and columns show input frames, temporal novelty maps, and selected positions. Colors indicate novelty percentiles, while teal squares mark retained tokens. Selection prioritizes strong temporal novelty responses while preserving spatial coverage, providing distributed local evidence for subsequent adaptation.}
\label{fig:token-positions}
\end{figure}

\paragraph{Spatial partition.}
We vary the spatial partition with eight temporal bins and a fixed budget of 256 tokens. The default $2\times2$ partition achieves 95.79\% AUC, exceeding the $1\times1$ setting by 2.04 percentage points, while $4\times4$ achieves 95.58\% in \Cref{fig:spatial-partition}. Regional quotas reserve tokens for each region, preventing strong matching responses in one area from dominating selection. The adaptation module therefore receives temporal evidence from across the scene and can jointly exploit cues from different regions.

\paragraph{Training heads and real reference fitting.}
\Cref{tab:reference-fitting} compares Linear, MLP, and Linear SVM heads with GMM, KNN, K-Means, and LOF scoring. Within each row, we first train the representation network with the corresponding classification head, then freeze it and fit the statistical reference models using only embeddings of real source training videos. These gains on fixed embeddings support combining source supervision with real reference modeling to detect unseen forgeries through deviations from real data.

\begin{table}[t]
\caption{Training only versus training followed by real-reference fitting on the AIGVDBench closed-source test. Each cell reports AUC (\%). Fitted scorers in each row use the same learned representation. Best in each column is bold and second best is underlined.}
\label{tab:reference-fitting}
\centering
\begingroup
\small
\setlength{\tabcolsep}{0pt}
\renewcommand{\arraystretch}{1.12}
\setlength{\aboverulesep}{2.5pt}
\setlength{\belowrulesep}{2.5pt}
\begin{tabular*}{\columnwidth}{@{\extracolsep{\fill}}lccccc@{}}
\toprule
\multirow{2}{*}{\shortstack[l]{Training\\head}}
& \multirow{2}{*}{\shortstack{Training\\only}}
& \multicolumn{4}{c}{\shortstack{Training +\\real-reference fitting}} \\
\cmidrule(lr){3-6}
& & GMM & K-Means & KNN & LOF \\
\midrule
Linear & \textbf{90.64} & \textbf{90.38} & \textbf{91.50} & \underline{94.08} & \underline{95.32} \\
MLP & 81.79 & 88.73 & 90.18 & 92.82 & 95.26 \\
Linear SVM & \underline{83.26} & \underline{90.17} & \underline{91.33} & \textbf{94.21} & \textbf{95.79} \\
\bottomrule
\end{tabular*}
\endgroup
\end{table}

The range across training heads decreases from 8.85 percentage points with direct predictions to 0.53 with LOF. These results indicate that real-reference scoring reduces the sensitivity of the final ranking to the training head in this comparison.

\paragraph{Visualization}
\label{sec:visualization}

We visualize the temporal matching responses and retained token positions to examine how selection distributes the evidence passed to representation adaptation. In \Cref{fig:token-positions}, retained tokens vary in location and number across the three timestamps, reflecting quotas assigned to spatiotemporal regions rather than individual frames.

\section{Conclusion}
\label{sec:conclusion}
In this paper, we examine the use of pretrained visual features for AI generated video detection, highlighting redundant token processing and the limited discrimination of features without task adaptation. We propose Punctum, a unified framework that prioritizes informative temporal evidence and adapts its contextual features to produce compact, discriminative video representations. Across recent pretrained image and video encoders, Punctum achieves consistent detection gains by selecting only about 1.4\% of feature tokens and applying targeted adaptation for downstream readout, delivering leading performance on AIGVDBench and GenVidBench.

\section*{LLM Usage Statement}
We used ChatGPT to assist with editing and refining author-produced text, code, and experimental analyses. The authors take full responsibility for the scientific content and final manuscript.

{
  \small
  \bibliographystyle{ieeenat_fullname}
  \bibliography{main}

@inproceedings{ma2025detecting,
  title={Detecting ai-generated video via frame consistency},
  author={Ma, Long and Yan, Zhiyuan and Guo, Qinglang and Liao, Yong and Yu, Haiyang and Zhou, Pengyuan},
  booktitle={2025 IEEE International Conference on Multimedia and Expo (ICME)},
  pages={1--6},
  year={2025},
  organization={IEEE}
}

@inproceedings{zheng2025d3,
  title={D3: Training-free ai-generated video detection using second-order features},
  author={Zheng, Chende and Suo, Ruiqi and Lin, Chenhao and Zhao, Zhengyu and Yang, Le and Liu, Shuai and Yang, Minghui and Wang, Cong and Shen, Chao},
  booktitle={2025 IEEE/CVF International Conference on Computer Vision (ICCV)},
  pages={1979--1989},
  year={2025},
  organization={IEEE}
}

@article{interno2026ai,
  title={Ai-generated video detection via perceptual straightening},
  author={Intern{\`o}, Christian and Geirhos, Robert and Olhofer, Markus and Liu, Sunny and Hammer, Barbara and Klindt, David},
  journal={Advances in neural information processing systems},
  volume={38},
  pages={20672--20705},
  year={2026}
}

@inproceedings{hyun2026split,
  title={SPLIT: Training-free AI-generated and partially edited video detection via spatial patch-level incoherence and temporal roughness},
  author={Hyun, Jongyeop and Kim, Hyounghun},
  booktitle={European Conference on Computer Vision},
  pages={504--522},
  year={2026},
  organization={Springer}
}

@article{shang2026temporal,
  title = {Temporal Slice Learning for {AI}-Generated Video Detection with 400$\times$ Fewer {FLOPs}},
  author={Shang, Wei and Li, Zhiyuan and He, Shengfeng},
  journal={arXiv preprint arXiv:2610.35148},
  year={2026}
}

@inproceedings{brokman2026training,
  title={Training-free Detection of Text-to-video Generations via Over-coherence},
  author={Brokman, Jonathan and Rachmil, Oren and Hofman, Omer and Betser, Roy and Giloni, Amit and Vainshtein, Roman and Kojima, Hisashi},
  booktitle={2026 IEEE/CVF Winter Conference on Applications of Computer Vision (WACV)},
  pages={3993--4003},
  year={2026},
  organization={IEEE}
}

@article{wang2026mtor,
  title={MTOR: Generalizable AI-Generated Video Detection with Multimodal Semantics and Temporal Over-Regularity},
  author={Wang, Hang and Shen, Chao and Zhang, Lei and Cheng, Zhi-Qi},
  journal={arXiv preprint arXiv:2610.06378},
  year={2026}
}

@article{ma2026your,
  title={Your one-stop solution for ai-generated video detection},
  author={Ma, Long and Xue, Zihao and Wang, Yan and Yan, Zhiyuan and Xu, Jin and Jiang, Xiaorui and Yu, Haiyang and Liao, Yong and Bi, Zhen},
  journal={arXiv preprint arXiv:2601.11035},
  year={2026}
}

@inproceedings{ni2026genvidbench,
  title={Genvidbench: A 6-million benchmark for ai-generated video detection},
  author={Ni, Zhenliang and Yan, Qiangyu and Huang, Mouxiao and Yuan, Tianning and Tang, Yehui and Hu, Hailin and Chen, Xinghao and Wang, Yunhe},
  booktitle={Proceedings of the AAAI Conference on Artificial Intelligence},
  volume={40},
  number={18},
  pages={15582--15590},
  year={2026}
}

@inproceedings{wang2020cnn,
  title={{CNN}-generated images are surprisingly easy to spot\ldots{} for now},
  author={Wang, Sheng-Yu and Wang, Oliver and Zhang, Richard and Owens, Andrew and Efros, Alexei A},
  booktitle={2020 IEEE/CVF Conference on Computer Vision and Pattern Recognition (CVPR)},
  pages={8692--8701},
  year={2020},
  organization={IEEE}
}

@inproceedings{tan2024rethinking,
  title={Rethinking the up-sampling operations in cnn-based generative network for generalizable deepfake detection},
  author={Tan, Chuangchuang and Zhao, Yao and Wei, Shikui and Gu, Guanghua and Liu, Ping and Wei, Yunchao},
  booktitle={Proceedings of the IEEE/CVF conference on computer vision and pattern recognition},
  pages={28130--28139},
  year={2024}
}

@inproceedings{ojha2023towards,
  title={Towards universal fake image detectors that generalize across generative models},
  author={Ojha, Utkarsh and Li, Yuheng and Lee, Yong Jae},
  booktitle={2023 IEEE/CVF Conference on Computer Vision and Pattern Recognition (CVPR)},
  pages={24480--24489},
  year={2023},
  organization={IEEE}
}

@article{corvi2026seeing,
  title={Seeing what matters: Generalizable ai-generated video detection with forensic-oriented augmentation},
  author={Corvi, Riccardo and Cozzolino, Davide and Prashnani, Ekta and De Mello, Shalini and Nagano, Koki and Verdoliva, Luisa},
  journal={Advances in neural information processing systems},
  volume={38},
  pages={26418--26446},
  year={2026}
}

@article{cheng2026revealing,
  title={Revealing Artifacts via Noise Amplification: A Novel Perspective for AI-Generated Video Detection},
  author={Cheng, Renxi and Gui, Jie and Wang, Hongsong},
  journal={arXiv preprint arXiv:2606.16742},
  year={2026}
}

@inproceedings{bai2024ai,
  title={Ai-generated video detection via spatial-temporal anomaly learning},
  author={Bai, Jianfa and Lin, Man and Cao, Gang and Lou, Zijie},
  booktitle={Chinese Conference on Pattern Recognition and Computer Vision (PRCV)},
  pages={460--470},
  year={2024},
  organization={Springer}
}

@inproceedings{chang2025far,
  title={How far are ai-generated videos from simulating the 3d visual world: A learned 3d evaluation approach},
  author={Chang, Chirui and Liu, Jiahui and Liu, Zhengzhe and Lyu, Xiaoyang and Huang, Yi-Hua and Tao, Xin and Wan, Pengfei and Zhang, Di and Qi, Xiaojuan},
  booktitle={2025 IEEE/CVF International Conference on Computer Vision (ICCV)},
  pages={10307--10317},
  year={2025},
  organization={IEEE}
}

@article{he2026motionphys,
  title={MotionPhys: Detecting AI-Generated Videos via Physical Consistency of Optical-Flow Trajectories},
  author={He, Haojin and Tan, Hao and Tan, Zichang and Liu, Ajian and Wan, Jun},
  journal={arXiv preprint arXiv:2608.20770},
  year={2026}
}

@article{zhang2026physics,
  title={Physics-driven spatiotemporal modeling for ai-generated video detection},
  author={Zhang, Shuhai and Lian, ZiHao and Yang, Jiahao and Li, Daiyuan and Pang, Guoxuan and Liu, Feng and Han, Bo and Li, Shutao and Tan, Mingkui},
  journal={Advances in neural information processing systems},
  volume={38},
  pages={174683--174730},
  year={2026}
}

@inproceedings{ben2026training,
  title={Training-free detection of generated videos via spatial-temporal likelihoods},
  author={Ben Hayun, Omer and Betser, Roy and Levi, Meir Yossef and Kassel, Levi and Gilboa, Guy},
  booktitle={Proceedings of the IEEE/CVF Conference on Computer Vision and Pattern Recognition},
  pages={16299--16310},
  year={2026}
}

@article{cao2026trace,
  title={TRACE: Trajectory Representation and Consistency Estimation for AI-Generated Video Detection},
  author={Cao, Huangsen and Yu, Siyao and Ding, Xin and Dong, Jianfeng and Wang, Yongwei and others},
  journal={arXiv preprint arXiv:2609.25775},
  year={2026}
}

@article{chen2026demamba,
  title={Demamba: Ai-generated video detection on million-scale genvideo benchmark},
  author={Chen, Haoxing and Hong, Yan and Huang, Zizheng and Xu, Zhuoer and Gu, Zhangxuan and Li, Yaohui and Lan, Jun and Zhu, Huijia and Zhang, Jianfu and Wang, Weiqiang and others},
  journal={Science China Information Sciences},
  volume={69},
  number={6},
  pages={162103},
  year={2026},
  publisher={Springer}
}

@article{cui2026rethinking,
  title={Rethinking the Readout: Unlocking Video Backbones for AI-Generated Video Detection},
  author={Cui, Manni and Qin, Ziheng and Wang, ZiAn and Liu, Ruiqi and Zou, Dianyuan and Wei, Jianglan and Zhou, Han and Liu, Yu and Xu, Jingrui and Wang, Wenhao and others},
  journal={arXiv preprint arXiv:2607.15321},
  year={2026}
}

@article{lai2026forensiczip,
  title={ForensicZip: More Tokens are Better but Not Necessary in Forensic Vision-Language Models},
  author={Lai, Yingxin and Yu, Zitong and Wang, Jun and Shen, Linlin and Xu, Yong and Cao, Xiaochun},
  journal={arXiv preprint arXiv:2603.12208},
  year={2026}
}

@article{ho2022video,
  title={Video diffusion models},
  author={Ho, Jonathan and Salimans, Tim and Gritsenko, Alexey and Chan, William and Norouzi, Mohammad and Fleet, David},
  journal={Advances in neural information processing systems},
  volume={35},
  pages={8633--8646},
  year={2022}
}

@article{singer2022make,
  title={Make-a-video: Text-to-video generation without text-video data},
  author={Singer, Uriel and Polyak, Adam and Hayes, Thomas and Yin, Xi and An, Jie and Zhang, Songyang and Hu, Qiyuan and Yang, Harry and Ashual, Oron and Gafni, Oran and others},
  journal={arXiv preprint arXiv:2209.14792},
  year={2022}
}

@article{hong2022cogvideo,
  title={Cogvideo: Large-scale pretraining for text-to-video generation via transformers},
  author={Hong, Wenyi and Ding, Ming and Zheng, Wendi and Liu, Xinghan and Tang, Jie},
  journal={arXiv preprint arXiv:2205.15868},
  year={2022}
}

@inproceedings{khachatryan2023text2video,
  title={Text2video-zero: Text-to-image diffusion models are zero-shot video generators},
  author={Khachatryan, Levon and Movsisyan, Andranik and Tadevosyan, Vahram and Henschel, Roberto and Wang, Zhangyang and Navasardyan, Shant and Shi, Humphrey},
  booktitle={2023 IEEE/CVF International Conference on Computer Vision (ICCV)},
  pages={15908--15918},
  year={2023},
  organization={IEEE}
}

@article{guo2023animatediff,
  title={Animatediff: Animate your personalized text-to-image diffusion models without specific tuning},
  author={Guo, Yuwei and Yang, Ceyuan and Rao, Anyi and Liang, Zhengyang and Wang, Yaohui and Qiao, Yu and Agrawala, Maneesh and Lin, Dahua and Dai, Bo},
  journal={arXiv preprint arXiv:2307.04725},
  year={2023}
}

@article{blattmann2023stable,
  title={Stable video diffusion: Scaling latent video diffusion models to large datasets},
  author={Blattmann, Andreas and Dockhorn, Tim and Kulal, Sumith and Mendelevitch, Daniel and Kilian, Maciej and Lorenz, Dominik and Levi, Yam and English, Zion and Voleti, Vikram and Letts, Adam and others},
  journal={arXiv preprint arXiv:2311.15127},
  year={2023}
}

@inproceedings{chen2024videocrafter2,
  title={Videocrafter2: Overcoming data limitations for high-quality video diffusion models},
  author={Chen, Haoxin and Zhang, Yong and Cun, Xiaodong and Xia, Menghan and Wang, Xintao and Weng, Chao and Shan, Ying},
  booktitle={2024 IEEE/CVF Conference on Computer Vision and Pattern Recognition (CVPR)},
  pages={7310--7320},
  year={2024},
  organization={IEEE}
}

@article{zhang2023i2vgen,
  title={I2vgen-xl: High-quality image-to-video synthesis via cascaded diffusion models},
  author={Zhang, Shiwei and Wang, Jiayu and Zhang, Yingya and Zhao, Kang and Yuan, Hangjie and Qin, Zhiwu and Wang, Xiang and Zhao, Deli and Zhou, Jingren},
  journal={arXiv preprint arXiv:2311.04145},
  year={2023}
}

@misc{xia2024musev,
  title={Musev: Infinite-length and high fidelity virtual human video generation with visual conditioned parallel denoising},
  author={Xia, Zhiqiang and Chen, Zhaokang and Wu, Bin and Li, Chao and Hung, Kwok-Wai and Zhan, Chao and He, Yingjie and Zhou, Wenjiang},
  journal={2024-06-06]. https://tmelyralab. github. io/MuseV\_Page},
  year={2024}
}

@article{brooks2024video,
  title={Video generation models as world simulators},
  author={Brooks, Tim and Peebles, Bill and Holmes, Connor and DePue, Will and Guo, Yufei and Jing, Leo and Schnurr, David and Taylor, Joe and Luhman, Troy and Luhman, Eric and others},
  journal={OpenAI Blog},
  volume={1},
  number={8},
  pages={1},
  year={2024}
}

@article{zheng2024open,
  title={Open-sora: Democratizing efficient video production for all},
  author={Zheng, Zangwei and Peng, Xiangyu and Yang, Tianji and Shen, Chenhui and Li, Shenggui and Liu, Hongxin and Zhou, Yukun and Li, Tianyi and You, Yang},
  journal={arXiv preprint arXiv:2412.20404},
  year={2024}
}

@inproceedings{yang2025cogvideox,
  title={Cogvideox: Text-to-video diffusion models with an expert transformer},
  author={Yang, Zhuoyi and Teng, Jiayan and Zheng, Wendi and Ding, Ming and Huang, Shiyu and Xu, Jiazheng and Yang, Yuanming and Hong, Wenyi and Zhang, Xiaohan and Feng, Guanyu and others},
  booktitle={International Conference on Learning Representations},
  volume={2025},
  pages={83048--83077},
  year={2025}
}

@article{yuan2024mora,
  title={Mora: Enabling generalist video generation via a multi-agent framework},
  author={Yuan, Zhengqing and Liu, Yixin and Cao, Yihan and Sun, Weixiang and Jia, Haolong and Chen, Ruoxi and Li, Zhaoxu and Lin, Bin and Yuan, Li and He, Lifang and others},
  journal={arXiv preprint arXiv:2403.13248},
  year={2024}
}

@article{wan2025wan,
  title={Wan: Open and advanced large-scale video generative models},
  author={Wan, Team and Wang, Ang and Ai, Baole and Wen, Bin and Mao, Chaojie and Xie, Chen-Wei and Chen, Di and Yu, Feiwu and Zhao, Haiming and Yang, Jianxiao and others},
  journal={arXiv preprint arXiv:2503.20314},
  year={2025}
}

@article{chen2025dual,
  title={Dual data alignment makes ai-generated image detector easier generalizable},
  author={Chen, Ruoxin and Xi, Junwei and Yan, Zhiyuan and Zhang, Ke-Yue and Wu, Shuang and Xie, Jingyi and Chen, Xu and Xu, Lei and Guan, Isabel and Yao, Taiping and others},
  journal={arXiv preprint arXiv:2505.14359},
  year={2025}
}

@article{liu2026mirror,
  title={Mirror: Manifold ideal reference reconstructor for generalizable ai-generated image detection},
  author={Liu, Ruiqi and Cui, Manni and Qin, Ziheng and Yan, Zhiyuan and Chen, Ruoxin and Han, Yi and Li, Zhiheng and Chen, Junkai and Chen, ZhiJin and Lin, Kaiqing and others},
  journal={arXiv preprint arXiv:2602.02222},
  year={2026}
}

@article{yan2024orthogonal,
  title={Orthogonal subspace decomposition for generalizable ai-generated image detection},
  author={Yan, Zhiyuan and Wang, Jiangming and Jin, Peng and Zhang, Ke-Yue and Liu, Chengchun and Chen, Shen and Yao, Taiping and Ding, Shouhong and Wu, Baoyuan and Yuan, Li},
  journal={arXiv preprint arXiv:2411.15633},
  year={2024}
}

@article{li2026preserving,
  title={Preserving Forgery Artifacts: AI-Generated Video Detection at Native Scale},
  author={Li, Zhengcen and Jiang, Chenyang and Zhao, Hang and Zhou, Shiyang and Mo, Yunyang and Gao, Feng and Yang, Fan and Shan, Qiben and Wu, Shaocong and Su, Jingyong},
  journal={arXiv preprint arXiv:2604.04634},
  year={2026}
}

@inproceedings{li2023uniformerv2,
  title={Uniformerv2: Unlocking the potential of image vits for video understanding},
  author={Li, Kunchang and Wang, Yali and He, Yinan and Li, Yizhuo and Wang, Yi and Wang, Limin and Qiao, Yu},
  booktitle={2023 IEEE/CVF International Conference on Computer Vision (ICCV)},
  pages={1632--1643},
  year={2023},
  organization={IEEE}
}

@article{tong2022videomae,
  title={Videomae: Masked autoencoders are data-efficient learners for self-supervised video pre-training},
  author={Tong, Zhan and Song, Yibing and Wang, Jue and Wang, Limin},
  journal={Advances in neural information processing systems},
  volume={35},
  pages={10078--10093},
  year={2022}
}

@article{bertasius2021space,
  title={Is space-time attention all you need for video understanding?},
  author={Bertasius, Gedas and Wang, Heng and Torresani, Lorenzo},
  journal={arXiv preprint arXiv:2102.05095},
  year={2021}
}

@inproceedings{carreira2017quo,
  title={Quo vadis, action recognition? a new model and the kinetics dataset},
  author={Carreira, Joao and Zisserman, Andrew},
  booktitle={2017 IEEE conference on computer vision and pattern recognition (CVPR)},
  pages={4724--4733},
  year={2017},
  organization={IEEE}
}

@inproceedings{feichtenhofer2019slowfast,
  title={Slowfast networks for video recognition},
  author={Feichtenhofer, Christoph and Fan, Haoqi and Malik, Jitendra and He, Kaiming},
  booktitle={2019 IEEE/CVF international conference on computer vision (ICCV)},
  pages={6201--6210},
  year={2019},
  organization={IEEE}
}

@article{bao2026activityforensics,
  title={ActivityForensics: A Comprehensive Benchmark for Localizing Manipulated Activity in Videos},
  author={Bao, Peijun and Luo, Anwei and Pan, Gang and Kot, Alex C and Jiang, Xudong},
  journal={arXiv preprint arXiv:2604.03819},
  year={2026}
}

@inproceedings{yan2025sanity,
  title={A sanity check for ai-generated image detection},
  author={Yan, Shilin and Li, Ouxiang and Cai, Jiayin and Hao, Yanbin and Jiang, Xiaolong and Hu, Yao and Xie, Weidi},
  booktitle={International Conference on Learning Representations},
  volume={2025},
  pages={70702--70720},
  year={2025}
}

@article{hong2024wildfake,
  title={Wildfake: A large-scale challenging dataset for ai-generated images detection},
  author={Hong, Yan and Zhang, Jianfu},
  journal={arXiv preprint arXiv:2402.11843},
  year={2024}
}

@article{yan2024df40,
  title={Df40: Toward next-generation deepfake detection},
  author={Yan, Zhiyuan and Yao, Taiping and Chen, Shen and Zhao, Yandan and Fu, Xinghe and Zhu, Junwei and Luo, Donghao and Wang, Chengjie and Ding, Shouhong and Wu, Yunsheng and others},
  journal={Advances in Neural Information Processing Systems},
  volume={37},
  pages={29387--29434},
  year={2024}
}

@article{tan2026agentic,
  title={Agentic Tool-Augmented Reasoning for Explainable Image Forgery Detection},
  author={Tan, Zhiya and Huang, Jing and Miao, Changtao and Tan, Lin and Zhang, Xin and Feng, Weiwei and Li, Jianshu and Zhou, Joey Tianyi},
  journal={arXiv preprint arXiv:2609.39066},
  year={2026}
}

@article{liu2026evidence,
  title={Evidence-Guided Detection, Localization and Explanation for Text-Centric Image Forensics},
  author={Liu, Peifeng and Li, Bin and Zhang, Qingsong and Yu, Yangxin and Chen, Leqing and Qiu, Xiaoye},
  journal={arXiv preprint arXiv:2609.02097},
  year={2026}
}

@article{sheng2026agidefect,
  title={AGIDefect-4K: A Richly Annotated Dataset for AI-Generated Image Defect Detection, Localization and Explanation},
  author={Sheng, Xiangfei and Zou, Weidong and Gu, Tianjiao and Yang, Zhichao and Chen, Pengfei and Li, Leida},
  journal={arXiv preprint arXiv:2608.20713},
  year={2026}
}

@article{li2026pate,
  title={PATE-Forensics: Perception-as-Tool for Explainable Deepfake Forensics with General-Purpose MLLMs},
  author={Li, Yaqi and Peng, Jielun and Wang, Yabin and Liu, Jincheng and Hong, Xiaopeng},
  journal={arXiv preprint arXiv:2608.18573},
  year={2026}
}

@article{wang2026tranx,
  title={TranX-Adapter: Bridging Artifacts and Semantics within MLLMs for Robust AI-generated Image Detection},
  author={Wang, Wenbin and Huang, Yuge and Xu, Jianqing and Yu, Yue and Yan, Jiangtao and Ding, Shouhong and Zhou, Pan and Luo, Yong},
  journal={arXiv preprint arXiv:2602.21716},
  year={2026}
}

@article{tan2026videoveritas,
  title={Videoveritas: Ai-generated video detection via perception pretext reinforcement learning},
  author={Tan, Hao and Lan, Jun and Shi, Senyuan and Tan, Zichang and Yu, Zijian and Zhu, Huijia and Wang, Weiqiang and Wan, Jun and Lei, Zhen},
  journal={arXiv preprint arXiv:2602.08828},
  year={2026}
}

@inproceedings{tan2026veritas,
  title={Veritas: Generalizable deepfake detection via pattern-aware reasoning},
  author={Tan, Hao and Tan, Zichang and Shi, Senyuan and Liu, Ajian and Song, Chuanbiao and Zhu, Huijia and Wang, Weiqiang and Wan, Jun and Lei, Zhen and others},
  booktitle={International Conference on Learning Representations},
  volume={2026},
  pages={66420--66477},
  year={2026}
}

@inproceedings{park2026vidguard,
  title={Vidguard-r1: Ai-generated video detection and explanation via reasoning mllms and rl},
  author={Park, Kyoungjun and Yang, Yifan and Yi, Juheon and Zheng, Shicheng and Muaz, Muhammad and Shen, Yifei and Han, Dongqi and Shan, Caihua and Qiu, Lili},
  booktitle={International Conference on Learning Representations},
  volume={2026},
  pages={108034--108058},
  year={2026}
}

@article{lee2026less,
  title={Less Supervision, Better Generalization: Weakly Supervised Fake Region Localization in Diffusion-Edited Images},
  author={Lee, Junhee and Jeon, Donghyeon and Kim, Taeoh and Kim, Beomyoung and Cho, MyeongAh},
  journal={arXiv preprint arXiv:2609.36882},
  year={2026}
}

@inproceedings{yan2026lorc,
  title={LoRC: Detecting AI-Generated Images via Low-Rank Collapse in Semantic Residuals},
  author={Yan, Haozhen and Chen, Ruoxin and Zhan, Jiahui and Wang, Bo and Xiao, Youchang and Ding, Shouhong and Zhang, Liqing and Yao, Taiping and Zhang, Jianfu},
  booktitle={European Conference on Computer Vision},
  pages={207--224},
  year={2026},
  organization={Springer}
}

@article{zou2026harnessing,
  title={Harnessing CLIP and DINO: An Uncertainty-Aware Cascaded Fusion Network for Generalizable Deepfake Image Detection},
  author={Zou, Xuechao and Zhou, Yi and Li, Kai and Zhang, Shun and Chen, Yuhui and Lang, Congyan and Xing, Junliang},
  journal={arXiv preprint arXiv:2609.07670},
  year={2026}
}

@article{wang2026fleet,
  title={Fleet: Few Shots Lead Effective AI-generated Image Detection},
  author={Wang, Jiaan and Liu, Sirui and Li, Yu and Yang, Kaiyuan and Cao, Juan and Tang, Sheng},
  journal={arXiv preprint arXiv:2606.31082},
  year={2026}
}

@article{zhou2026pgc,
  title={PGC: Peak-Guided Calibration for Generalizable AI-Generated Image Detection},
  author={Zhou, Xiaoyu and Fei, Jianwei and Yu, Peipeng and Xie, Jingchang and Cheng, Chong and Xia, Zhihua},
  journal={arXiv preprint arXiv:2605.21207},
  year={2026}
}

@article{li2026reduce,
  title={Reduce the Artifacts Bias for More Generalizable AI-Generated Image Detection},
  author={Li, Yiheng and Yang, Yang and Wang, Wenhao and Tan, Zichang and Lin, Zecheng and Gao, Li and Lei, Zhen},
  journal={arXiv preprint arXiv:2605.14486},
  year={2026}
}

@inproceedings{mu2026no,
  title={No pixel left behind: A detail-preserving architecture for robust high-resolution AI-generated image detection},
  author={Mu, Lianrui and Hu, Haoji and Zou, Xingze and Bai, Jianhong and Hu, Jiaqi},
  booktitle={International Conference on Learning Representations},
  volume={2026},
  pages={80332--80355},
  year={2026}
}

@inproceedings{mur2026v,
  title={V-jepa 2.1: Unlocking dense features in video self-supervised learning},
  author={Mur-Labadia, Lorenzo and Muckley, Matthew and Bar, Amir and Assran, Mido and Sinha, Koustuv and Rabbat, Mike and LeCun, Yann and Ballas, Nicolas},
  booktitle={European Conference on Computer Vision},
  pages={671--689},
  year={2026},
  organization={Springer}
}

@inproceedings{li2023blip,
  title={Blip-2: Bootstrapping language-image pre-training with frozen image encoders and large language models},
  author={Li, Junnan and Li, Dongxu and Savarese, Silvio and Hoi, Steven},
  booktitle={International conference on machine learning},
  pages={19730--19742},
  year={2023},
  organization={PmLR}
}
}
\end{document}

\twocolumn[{%
  \centering
  \Large Supplementary Material\par
  \vspace{1em}
  \begin{minipage}{\textwidth}
    \centering
    \includegraphics[width=\textwidth]{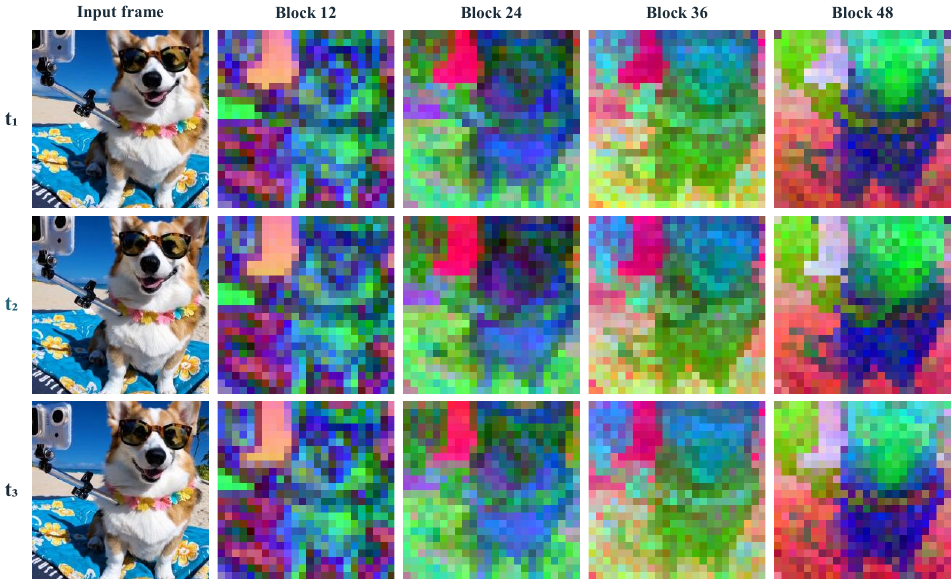}
    \captionof{figure}{\textbf{Layerwise V-JEPA features across time.} The rows show three time points at approximately 5.07, 10.13, and 15.20\,s. The left column shows the aligned input frames. The four remaining columns show the blocks used by the detector.}
    \label{fig:supp-vjepa-layers}
  \end{minipage}
  \par\vspace{0.7em}
}]

\section{Layerwise Features Across Encoders}
\label{sec:supp-visuals}
\label{sec:supp-layerwise}

We visualize patch features from seven frozen encoders on a Sora-generated video from the AIGVDBench closed-source split. We uniformly sample 64 frames for V-JEPA~2.1 2B and extract features from blocks 12, 24, 36, and 48 before token selection and adaptation. Each displayed temporal bin is paired with its first sampled frame, shown with the same center crop used by V-JEPA. For the cross-encoder comparison at $t_2$, DINOv2, I-JEPA, and OpenCLIP process the reference frame. InternVideo2, VideoMAEv2, and X-CLIP process windows of 4, 16, and 8 sampled frames, respectively, each containing that frame.

\begin{figure*}[t]
  \centering
  \includegraphics[width=\textwidth]{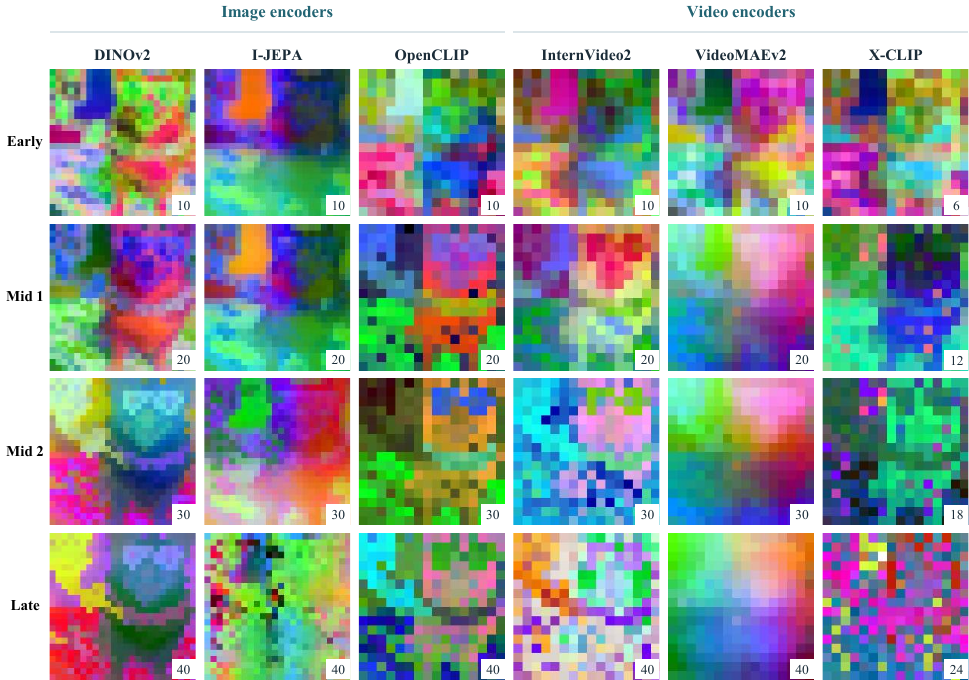}
  \caption{\textbf{Layerwise features across encoders at $t_2$.} The panels are aligned to the middle time point of Fig.~\ref{fig:supp-vjepa-layers}. Columns correspond to encoders, and rows follow increasing depth. Each panel is labeled with its one-based block index.}
  \label{fig:supp-other-layers}
\end{figure*}

For each encoder block, we project the displayed patch vectors onto their first three principal components. We clip the projected values at the 1st and 99th percentiles of each component and linearly rescale them to the corresponding RGB channel. In Fig.~\ref{fig:supp-vjepa-layers}, block 12 preserves fine texture variation around the patterned blanket. Blocks 36 and 48 form larger, coherent regions around the dog's head and torso, with similar spatial layouts across the three time points. In this example, the feature maps shift from local texture detail at shallow depth to structure aligned with object parts at greater depth. Figure~\ref{fig:supp-other-layers} shows a similar object-aligned region around the dog's head in DINOv2 blocks 30 and 40 at $t_2$. The deepest VideoMAEv2 block shown exhibits broad spatial gradients, and X-CLIP block 24 retains finer patch-level variation. The complementary cues across V-JEPA depths motivate our adaptive layer fusion. We derive layer weights from full-grid feature summaries for each video, allowing the relative contributions of fine texture and object-level structure to vary with the input.

\section{Video-Level Case Study}
\label{sec:supp-cases}

\begin{figure*}[t]
  \centering
  \includegraphics[width=\textwidth]{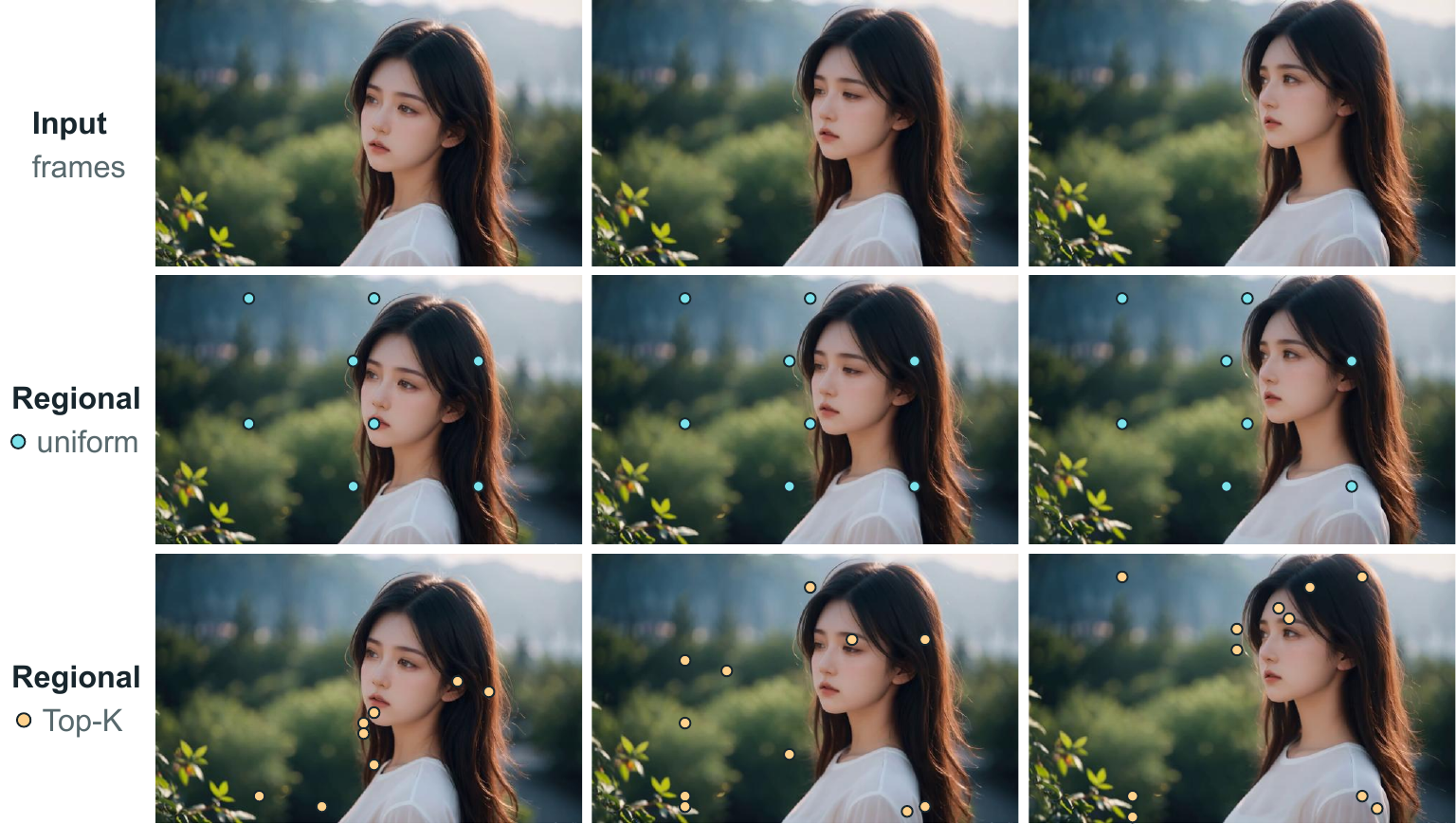}
  \caption{\textbf{Token selection and video-level prediction on a generated video.} The top row shows the original frames. The middle and bottom rows overlay the patch centers selected by regional uniform sampling and regional Top-$K$, respectively. The right panel shows representative Top-$K$ locations, the token count at each displayed time bin, and the video-level prediction.}
  \label{fig:supp-predictions}
\end{figure*}

Figure~\ref{fig:supp-predictions} illustrates how regional uniform sampling and regional Top-$K$ allocate the same budget of 256 positions on an example video. Both strategies use the same spatiotemporal partition, allowing us to compare how they select locations within each region. We overlay the selected patch centers on frames at 1.37, 2.70, and 4.07\,s.

Regional Top-$K$ gives priority to locations with weak matches in adjacent time slices. Each spatiotemporal region has a fixed quota that can be distributed across its slices. This lets selection concentrate on locally distinctive features while retaining coverage across the video. For the example shown, our detector classifies the video as generated with a source-calibrated upper-tail probability of $p=0.0393$ at $\alpha=0.05$.

\section{Adapters and Layer Fusion}
\label{sec:supp-representation}
\label{sec:supp-adapters}

\paragraph{Experimental setup.} The feature maps in Fig.~\ref{fig:supp-vjepa-layers} show that different depths preserve different cues. We examine whether these features benefit from separate adapters before fusion and whether the contribution of each depth should depend on the video. All variants use the same frozen backbone, selected positions, and Q-Former readout. We evaluate on the full AIGVDBench closed-source test set. The V-JEPA~2.1 backbone and Q-Former body are frozen. Each configuration shares 256 regional Top-$K$ positions across blocks 12, 24, 36, and 48. A shared bridge projects the 1,664-dimensional features into 1,408 dimensions. The adapter bottleneck has width 32, and the Q-Former uses four learnable queries. We optimize the trainable components with the squared hinge objective of a linear SVM.

\begin{table}[t]
  \centering
  \caption{Adapter and layer-fusion ablation on AIGVDBench. Bold marks the default configuration.}
  \label{tab:supp-adapters}
  \small
  \setlength{\tabcolsep}{4pt}
  \begin{tabular*}{\columnwidth}{@{}l@{\extracolsep{\fill}}cc@{}}
    \toprule
    Adapter & Layer fusion & AUC (\%) \\
    \midrule
    None           & Equal weights          & 93.61 \\
    Shared         & Equal weights          & 93.33 \\
    Layer-specific & Equal weights          & 94.07 \\
    None           & Global + position-wise & 95.76 \\
    Shared         & Global + position-wise & 95.60 \\
    Layer-specific & Global + position-wise & 96.01 \\
    Layer-specific & Learned static         & 93.79 \\
    Layer-specific & Position-wise          & 95.19 \\
    Layer-specific & Global                 & \textbf{95.79} \\
    \bottomrule
  \end{tabular*}
\end{table}

Layer-specific adapters allow the detector to adjust shallow and deep features independently before combining them. They outperform a shared adapter under both matched fusion rules in Table~\ref{tab:supp-adapters}. The larger gains come from adaptive fusion, with joint global and position-wise weighting improving AUC by 1.94--2.27 percentage points over equal weighting across the three adapter settings.

Global weighting uses the video content to determine the contribution of each depth and shares the resulting weights across all selected positions. With layer-specific adapters, it improves AUC by 2.00 percentage points over learned static weights. Adding position-wise weights gives a further gain of 0.22 percentage points, placing the default global rule close to the best tested fusion.

\section{Video Readout}

\subsection{Layer Context and Readout Comparisons}
\label{sec:supp-readout}

Sparse selection determines which locations are passed to the readout. We examine whether layer weighting benefits from context beyond those locations and whether learnable queries can aggregate the selected features more effectively than mean pooling. Each readout pair uses the same token selection, adapter design, and layer-fusion rule. We use the same configuration as in Sec.~\ref{sec:supp-adapters}. All configurations retain 256 positions and produce a 768-dimensional video representation. Within each readout pair, we fix token selection, the adapter design, and the layer-fusion rule.

\begin{table*}[t]
  \centering
  \caption{Matched readout and layer-context comparisons on AIGVDBench. $\Delta$AUC is the Q-Former AUC minus the mean-readout AUC within each pair, in percentage points, computed before rounding. AUC and bAcc are percentages. Bold marks the default configuration.}
  \label{tab:supp-readout}
  \small
  \setlength{\tabcolsep}{4pt}
  \begin{tabular*}{\textwidth}{@{}l@{\extracolsep{\fill}}cccccc@{}}
    \toprule
    Selection & Adapter & Layer fusion and context & Video readout &
    AUC & $\Delta$AUC & bAcc \\
    \midrule
    \multirow{2}{*}{Regional uniform} &
    \multirow{2}{*}{None} &
    \multirow{2}{*}{Equal weights} &
    Mean + linear projection & 86.48 &/ & 70.32 \\
    & & & Q-Former & 91.17 & +4.69 & 78.50 \\
    \addlinespace
    \multirow{2}{*}{Regional Top-$K$} &
    \multirow{2}{*}{None} &
    \multirow{2}{*}{Equal weights} &
    Mean + linear projection & 78.41 &/ & 63.00 \\
    & & & Q-Former & 93.61 & +15.20 & 81.84 \\
    \addlinespace
    \multirow{2}{*}{Regional uniform} &
    \multirow{2}{*}{Layer-specific} &
    \multirow{2}{*}{Global (full-grid mean)} &
    Mean + linear projection & 86.56 &/ & 70.09 \\
    & & & Q-Former & 91.85 & +5.30 & 78.59 \\
    \midrule
    Regional Top-$K$ & Layer-specific & Global (selected mean) & Q-Former & 95.45 &/ & 86.48 \\
    \addlinespace
    \multirow{2}{*}{Regional Top-$K$} &
    \multirow{2}{*}{Layer-specific} &
    \multirow{2}{*}{Global (full-grid mean)} &
    Mean + linear projection & 76.26 &/ & 60.22 \\
    & & & Q-Former (default) & \textbf{95.79} & +19.54 & \textbf{87.29} \\
    \bottomrule
  \end{tabular*}
\end{table*}

\paragraph{Context for layer weighting.} The selected tokens emphasize locations with weak temporal matches. Full-grid summaries give the weighting network access to the broader video context when determining how much each depth should contribute. Replacing the mean over the 256 selected positions with the mean over all 18,432 positions improves pooled AUC from 95.45\% to 95.79\%, balanced accuracy from 86.48\% to 87.29\%, and worst-generator AUC from 90.48\% to 91.42\%. Both configurations read the same 256 selected tokens with Q-Former. The largest gain is 0.94 percentage points in worst-generator AUC.

\paragraph{Video readout.} Mean readout averages the fused features across positions before a trainable projection from 1,408 to 768 dimensions. Q-Former instead averages the states of four learned queries that attend to these features. On regional Top-$K$ tokens, Q-Former improves pooled AUC by 15.20 percentage points with equal layer weights and no adapters, and by 19.54 points with layer-specific adapters and global fusion.

In both pairs, Q-Former also improves worst-generator AUC. With layer-specific adapters and full-grid fusion context, replacing mean readout with Q-Former raises worst-generator AUC from 66.01\% to 91.42\%. Balanced accuracy, the mean of real and generated video recalls at the source-calibrated threshold, increases from 60.22\% to 87.29\%.

\subsection{Query Budget and Detection Performance}
\label{sec:supp-sensitivity}
\label{sec:supp-queries}

The query count controls how many summaries the readout extracts from the selected features before aggregating them into a video representation. We therefore vary this count at a fixed token budget to assess how many queries are needed for effective readout, while fixing the Q-Former body, the 256 selected positions, and the 768-dimensional output.

\begin{table}[t]
  \centering
  \caption{Sensitivity to query count on \mbox{AIGVDBench}. Parameter counts cover query embeddings only. Bold marks the best AUC.}
  \label{tab:supp-queries}
  \small
  \setlength{\tabcolsep}{2.4pt}
  \begin{tabular*}{\columnwidth}{@{}l@{\extracolsep{\fill}}*{6}{c}@{}}
    \toprule
    \textbf{Learnable queries} & 1 & 4 & 8 & 16 & 32 & 48 \\
    \midrule
    Query parameters & 768 & 3,072 & 6,144 & 12,288 & 24,576 & 36,864 \\
    AUC (\%) & 95.35 & 95.79 & 95.53 & 95.66 & \textbf{96.17} & 95.49 \\
    \bottomrule
  \end{tabular*}
\end{table}

Across the six tested query counts in Table~\ref{tab:supp-queries}, AUC stays within 95.35--96.17\%. The highest AUC is 96.17\% with 32 queries, 0.38 percentage points above the default four-query configuration. AUC drops to 95.49\% at 48 queries. The four-query setting uses one-eighth as many query parameters as the 32-query setting.

\section{Scorer Sensitivity}
\label{sec:supp-scorers}

We assess hyperparameter sensitivity by varying the settings of four statistical scorers while keeping the video representations fixed.

\begin{table}[t]
  \centering
  \caption{Scorer sensitivity on \mbox{AIGVDBench}. Values are AUC (\%). Bold marks the best AUC for each scorer.}
  \label{tab:supp-scorers}
  \small
  \setlength{\tabcolsep}{1.5pt}
  \begin{tabular*}{\columnwidth}{@{}c@{\extracolsep{\fill}}*{6}{c}@{}}
    \toprule
    LOF & Neighbors & 3 & 5 & 7 & 10 & 20 \\
        & AUC & 94.32 & 95.79 & 96.32 & \textbf{96.62} & 96.55 \\
    \midrule[0.35pt]
    KNN & Neighbors & 3 & 5 & 7 & 10 & 20 \\
        & AUC & \textbf{94.39} & 94.21 & 94.07 & 93.89 & 93.46 \\
    \midrule[0.35pt]
    GMM & Components & 1 & 2 & 4 & 8 & 16 \\
        & AUC & 87.26 & 88.96 & 90.17 & 91.53 & \textbf{92.31} \\
    \midrule[0.35pt]
    K-Means & Clusters & 2 & 4 & 8 & 16 & 32 \\
            & AUC & 88.77 & 90.35 & 91.33 & 92.44 & \textbf{93.16} \\
    \bottomrule
  \end{tabular*}
\end{table}

LOF reaches the highest AUC in Table~\ref{tab:supp-scorers} at $k=10$, with a spread of 0.30 percentage points across the tested values $k\in\{7,10,20\}$. The default setting achieves 95.79\% AUC, 1.40 percentage points above the best result among the other scorers.

\section{Analysis of Reference Set Size}
\label{sec:supp-bank}

We vary the number of real source training videos used to construct the statistical reference to assess whether a smaller reference set can maintain detection performance.

\begin{table}[t]
  \centering
  \caption{Sensitivity to reference set size on AIGVDBench. Bold marks the results for the full reference set.}
  \label{tab:supp-bank}
  \small
  \setlength{\tabcolsep}{0pt}
  \begin{tabular}{@{}*{5}{>{\centering\arraybackslash}m{0.2\columnwidth}}@{}}
    \toprule
    \shortstack{Reference\\videos} & Share \% & AUC \% & bAcc \% & FPR \% \\
    \midrule
       500 &   3.6 & 94.02 & 82.73 & 4.90 \\
     1,000 &   7.1 & 94.90 & 83.63 & 4.95 \\
     2,000 &  14.3 & 95.51 & 85.72 & 4.95 \\
     4,000 &  28.6 & 95.91 & 87.16 & 5.00 \\
     8,000 &  57.1 & 95.90 & 87.05 & 5.85 \\
    14,000 & 100.0 & \textbf{95.79} & \textbf{87.29} & \textbf{5.55} \\
    \bottomrule
  \end{tabular}
\end{table}

As shown in Table~\ref{tab:supp-bank}, Punctum's detection performance is relatively insensitive to reference set size. Using 28.6\% of the full reference set, our detector achieves 95.91\% AUC and 87.16\% balanced accuracy, both within 0.13 percentage points of the full-set results. The observed false positive rate is 5.00\%, compared with 5.55\% for the full reference set.

% \section{Detector Efficiency}
% \label{sec:supp-efficiency}

% Table~\ref{tab:supp-efficiency} pairs end-to-end latency with the cost of scoring cached features. This distinction is relevant to Punctum because selection retains 256 locations for downstream processing after dense backbone encoding. P50, P95, and throughput compare latency and sustained processing speed on the same set of videos within each benchmark. Per-video GFLOPs and energy quantify computation and measured energy use.

% \FinishLeftColumn

% Model size, peak CPU and GPU memory, and per-video cache size characterize deployment costs. Trainable parameter count and training GPU hours describe the scope and cost of parameter updates. Fitting and calibration time measures the preparation cost of the statistical scoring stage.